\ifdefined\pdfminorversion\pdfminorversion=7\relax\fi
\documentclass[10pt,twocolumn,letterpaper]{article}
\PassOptionsToPackage{table}{xcolor}
\usepackage[pagenumbers]{cvpr}
\usepackage{graphicx,booktabs,amsmath,amssymb,xcolor,microtype}

\usepackage{colortbl}
\usepackage[normalem]{ulem}

\definecolor{cvgtablefill}{HTML}{E7EFF7}
\colorlet{cvgbestfill}{cvgtablefill}
\colorlet{cvgheaderfill}{cvgtablefill}
\AtBeginDocument{\colorlet{cvgrow}{cvgtablefill}}
\newcommand{\CVGBest}[1]{\cellcolor{cvgbestfill}\textbf{#1}}

\newsavebox{\cvgtablebox}
\newcommand{\CVGTable}[2]{%
  \begingroup
  \small\def\cvgtablefont{9}%
  \renewcommand{\arraystretch}{1.10}%
  \setlength{\tabcolsep}{6pt}%
  \sbox{\cvgtablebox}{\ignorespaces#2\unskip}%
  \ifdim\wd\cvgtablebox>\linewidth
    \setlength{\tabcolsep}{4pt}%
    \sbox{\cvgtablebox}{\ignorespaces#2\unskip}%
  \fi
  \ifdim\wd\cvgtablebox>\linewidth
    \setlength{\tabcolsep}{2.5pt}%
    \sbox{\cvgtablebox}{\ignorespaces#2\unskip}%
  \fi
  \ifdim\wd\cvgtablebox>\linewidth
    \footnotesize\def\cvgtablefont{8}%
    \sbox{\cvgtablebox}{\ignorespaces#2\unskip}%
  \fi
  \typeout{CVGTABLE|#1|font=\cvgtablefont|width=\the\wd\cvgtablebox|limit=\the\linewidth}%
  \ifdim\wd\cvgtablebox>\linewidth
    \typeout{CVGTABLE-OVERFLOW|#1}%
  \fi
  \def\tabular##1{%
    \csname tabular*\endcsname{\linewidth}{@{}@{\extracolsep{\fill}}##1@{}}}%
  \sbox{\cvgtablebox}{\ignorespaces#2\unskip}%
  \usebox{\cvgtablebox}%
  \endgroup
}

\usepackage{pgfplots}
\usepackage{placeins,needspace,flushend}
\usepackage{booktabs}
\usepackage{colortbl}
\usepackage{tabularx}
\colorlet{mainmodel}{white}
\colorlet{maincvg}{cvgtablefill}
\definecolor{mainaccent}{HTML}{2D5A7B}

\definecolor{cvgrow}{RGB}{242,245,248}

\pgfplotsset{compat=1.18}
\pgfplotsset{sdlaxis/.style={width=0.315\textwidth,height=0.28\textwidth,
		xlabel={Input tokens / query},ylabel={Accuracy (\%)},
		label style={font=\scriptsize},tick label style={font=\scriptsize},
		title style={font=\small},scaled x ticks=false,
		x tick label style={/pgf/number format/1000 sep={}},
		grid=major,grid style={gray!15},axis line style={gray!50},
		enlargelimits=false,clip=false}}

\definecolor{cvprblue}{rgb}{0.21,0.49,0.74}
\usepackage[pagebackref,breaklinks,colorlinks,allcolors=cvprblue]{hyperref}

\title{Compact Visual Guidance: Efficient Multimodal Skills for Laboratory Perception}
\author{%
  Feifei Chen$^{1}$\quad Tong Tong$^{2}$\quad Haochen Han$^{3}$\quad Weijia Wu$^{4}$\quad Alex Jinpeng Wang$^{1}$\\[3pt]
  {\normalsize $^{1}$\,Central South University, China\qquad $^{2}$\,Beijing University of Posts and Telecommunications, China}\\[1pt]
  {\normalsize $^{3}$\,Peng Cheng Laboratory, China\qquad $^{4}$\,National University of Singapore, Singapore}%
}
\hypersetup{pdftitle={Compact Visual Guidance: Efficient Multimodal Skills for Laboratory Perception},
  pdfauthor={Feifei Chen, Tong Tong, Haochen Han, Weijia Wu, Alex Jinpeng Wang}}

\makeatletter
\newsavebox{\cvgheadingbox}
\renewcommand{\paragraph}[1]{%
  \par\if@nobreak\else\addvspace{.5em}\fi%
  \sbox{\cvgheadingbox}{\bfseries #1}%
  \ifdim\wd\cvgheadingbox>\linewidth
    {\noindent\raggedright\interlinepenalty=10000\bfseries #1\par}%
    \nobreak\vspace{2pt}\noindent
  \else
    \noindent\usebox{\cvgheadingbox}\enspace
  \fi\ignorespaces}
\makeatother

\makeatletter
\patchcmd{\@maketitle}{\vskip .375in}{\vskip 17pt}{}{}
\patchcmd{\@maketitle}{\vspace*{24pt}}{\vspace*{16pt}}{}{}
\patchcmd{\@maketitle}{\vspace*{12pt}}{\vspace*{7pt}}{}{}
\apptocmd{\@maketitle}{%
    \par
    \noindent
    \begin{minipage}{\textwidth}
        \centering
        \includegraphics[width=0.97\linewidth]
        {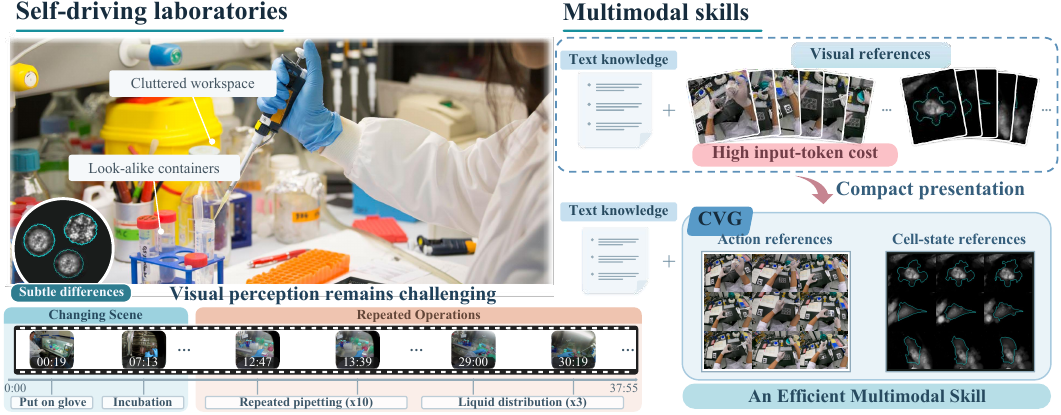}

        \captionsetup{hypcap=false}%
        \captionof{figure}{%
        \textbf{Compact Visual Guidance (CVG) for efficient
        laboratory perception.}
        Laboratory perception faces challenges from cluttered
        workspaces, similar-looking containers, subtle cell-state
        differences, and repeated operations across long
        experimental sequences.
        Multimodal skills combine textual knowledge with visual
        references to support action and cell-state recognition,
        but supplying references as separate images incurs
        substantial input-token overhead.
        CVG organizes the same labeled reference collection into
        compact, reusable visual pages,
        \textit{preserving reference identities, labels, and order
        while reducing visual-input cost.}}
        \label{fig:skill_motivation_overview}
    \end{minipage}
    \par
   \vspace{6pt}
}{}{\PackageError{teaser}{Could not attach teaser to title}{}}
\makeatother

\begin{document}
\raggedend
	\maketitle

\begingroup
\frenchspacing
\setlength{\textfloatsep}{8pt plus 2pt minus 2pt}
\setlength{\dbltextfloatsep}{8pt plus 2pt minus 2pt}
\setlength{\floatsep}{8pt plus 2pt minus 2pt}
\setlength{\dblfloatsep}{8pt plus 2pt minus 2pt}
\setlength{\intextsep}{8pt plus 2pt minus 2pt}
\renewcommand{\topfraction}{0.90}
\renewcommand{\dbltopfraction}{0.93}
\renewcommand{\textfraction}{0.10}
\renewcommand{\floatpagefraction}{0.75}
\renewcommand{\dblfloatpagefraction}{0.75}

\begin{abstract}
     Self-driving laboratories (SDLs) depend on visual perception to recognize operator actions and cellular states, yet these judgments hinge on fine-grained, protocol-specific cues that general-purpose vision-language models (VLMs) often miss without task context.
    Task-specific visual examples offer a training-free remedy, but repeatedly supplying references as separate images incurs substantial input cost.
    We introduce  \textbf{Compact Visual Guidance (CVG)}, an input-efficient multimodal skill that organizes labeled visual references into compact, reusable pages through grid packing, resolution scaling, and bounded pagination to improve the trade-off between recognition accuracy and input efficiency. These pages are constructed once per skill, independently of individual queries, and reused across subsequent queries.
    Experiments on four laboratory perception benchmarks show that CVG \textbf{substantially reduces input-token usage} while achieving higher recognition accuracy in multiple model–dataset settings. Further analysis reveals that reference presentation can alter class prediction tendencies in model-dependent ways. These findings highlight visual reference presentation as an important design dimension for efficient, reusable multimodal skills in laboratory perception.
\end{abstract}

\section{Introduction}
\label{sec:introduction}

Self-driving laboratories (SDL) aim to automate scientific experiments and accelerate biological or chemical research~\cite{zhou2025lira,du2026eaa,tom2024selfdriving}.
Achieving this goal requires AI to possess robust foundational knowledge and strong organizational capabilities~\cite{boiko2023autonomous,bran2024augmenting}.
Recently, models such as GPT-6-Astra~\cite{zhang2026unexpected} have demonstrated the ability to control embodied systems, such as robotic arms, through zero-shot generalization.
This remarkable capability highlights the rapid progress of large language models (LLM) and AI agents, bringing the realization of SDL closer to reality.
\textbf{Nevertheless, visual perception in complex laboratory environments remains a major challenge}~\cite{zhou2025lira,du2026eaa,xu2026expvid}.

Scientific research activities in a laboratory are often long-duration, potentially spanning an entire day~\cite{cui2023probio,yagi2025finebio}.
These activities involve complex sequences of continuous operations and temporal dependencies. Models must identify critical events over extended periods, posing significant challenges for visual perception.
Furthermore, laboratory environments are characterized by complex scenes filled with diverse instruments, materials, and intricate interactions, making visual understanding exceptionally demanding
and requiring high precision.
As shown in  Figure~\ref{fig:skill_motivation_overview}, we present a 38-minute first-person video recorded in a biological laboratory~\cite{huang2024egoexolearn}.
Researchers move frequently between different equipment areas to perform experimental procedures, which involve repetitive operations following specific temporal sequences.
Furthermore, experimental samples undergo continuous state changes throughout the process, making these changes difficult to observe and document.

These observations motivate us to introduce multi-modal skills~\cite{jiang2026visualskill,zhang2026mmskills}, which provide visual references and scientific knowledge to enhance laboratory understanding.
However, incorporating raw visual references incurs considerable computational overhead.
For example, feeding 10 raw images (1920 × 1440) into GPT-5.6-Sol model consumes approximately 32.4K visual tokens~\cite{openai_image_calculator}.
This motivates \textbf{a more efficient paradigm that minimizes visual input while preserving the usefulness of visual guidance.}

To this end, we propose \textbf{Compact Visual Guidance (CVG)},
an input-efficient multimodal skill that requires no additional training.
The idea is simple: CVG organizes all labeled visual references into compact mosaic pages without discarding any examples. The resulting skill can be reused across queries within the same task.

We applied three powerful models to evaluate the accuracy-efficiency trade-off of CVG in four lab perception benchmarks.
Our results first show that multimodal skills with
labeled visual references outperform the no-reference
baseline across all twelve model--dataset comparisons.
Compared with All References, both single-page and
bounded-page CVG reduce mean input-token usage
across all twelve comparisons, while bounded-page
CVG achieves higher accuracy in six of them.
On QPI, a time-lapse cell-death classification task,
Gemini 3.8 Flash with bounded-page CVG improves
recognition accuracy from \textbf{47.71\% to 57.80\%},
while reducing input-token usage by \textbf{83.2\%}
(approximately 17.3k fewer input tokens per request).
These results demonstrate the potential of compact
visual references for efficient laboratory perception.

Our contributions are summarized as follows:
\begin{itemize}
    \item \textbf{Visual reference presentation for
        multimodal skills.}
    We formulate the organization of a fixed,
    labeled reference collection as an input-level
    design problem for reusable VLM recognition,
    separating reference presentation from
    reference selection.

    \item \textbf{Compact Visual Guidance.}
    We introduce a deterministic, query-independent
    bounded-page construction that organizes
    labeled references into reusable visual pages
    while preserving their identities, annotations,
    and supplied order.

   \item \textbf{Recognition--cost characterization.}
We evaluate CVG across laboratory perception tasks
and VLMs, characterizing its input-token savings
and task- and model-dependent recognition outcomes.
We further analyze sensitivity to pagination and
visual layout, as well as model-dependent shifts
in class predictions.
\end{itemize}

	\section{Related Work}
	\label{sec:related}

\subsection{Laboratory Visual Perception}
Visual perception plays an important role in interpreting
experimental operations and sample states in self-driving
laboratories. LIRA~\cite{zhou2025lira} integrates visual
localization, error inspection, and reasoning into robotic
laboratory workflows, while Experiment Automation
Agents~\cite{du2026eaa} combine multimodal reasoning
and tool use for automated microscopy.
Beyond integrated systems, BioVL~\cite{nishimura2021biovl},
ProBio~\cite{cui2023probio}, and
FineBio~\cite{yagi2025finebio} study laboratory activities
involving fine-grained actions and complex experimental
procedures.
Recent evaluations further reveal that multimodal models
still struggle with subtle visual distinctions and
temporal state changes~\cite{xu2026expvid}.
These studies highlight both the importance and the
challenges of fine-grained laboratory perception.

\subsection{Multimodal Skills for AI Agents}
Multimodal in-context learning enables vision-language
models to use visual and textual examples for
task-specific prediction without parameter updates.
Flamingo~\cite{alayrac2022flamingo} demonstrates few-shot
learning from interleaved image--text examples, while
VL-ICL Bench~\cite{zong2025vlicl} evaluates the
capabilities and limitations of multimodal in-context
learning. Recent studies further show that demonstration
selection, ordering, and prompt construction can influence
model performance~\cite{qin2024factors}.
Beyond individual prompts, recent works explore
packaging multimodal knowledge into reusable skills.
MMSkills~\cite{zhang2026mmskills} combines textual
procedures, state cards, and visual keyframes with
selective access during agent execution, while
VISUALSKILL~\cite{jiang2026visualskill} organizes
reusable instructions and visual figures for
computer-use agents.
These studies demonstrate how visual examples can
provide task-specific context and how multimodal
knowledge can be organized into reusable skills.

\subsection{Efficient Visual Compression}
In video understanding, IG-VLM arranges sampled video frames
into a single image grid, while Video Panels combines sampled
frames into composite images to increase temporal coverage
under a limited input budget~\cite{kim2024igvlm,doorenbos2026videopanels}.
However, spatial composition does not consistently improve
model understanding. MIRB compares separate-image and
concatenated-image inputs on selected tasks and reports
model-dependent performance changes~\cite{zhao2024mirb}.

Other studies improve input efficiency through visual token
compression and resolution allocation.
PVC introduces learned progressive encoding and compression
of visual features~\cite{yang2025pvc}.
At the input level, mmVB learns a query-conditioned budgeter
that resizes individual images before they enter the vision
encoder of a frozen multimodal large language model (MLLM).
It preserves all input images and demonstrates transfer
to black-box APIs~\cite{rahman2026visualtokens}.

Unlike prior work, we propose Compact Visual Guidance (CVG), a training-free method that organizes fixed, labeled visual references into compact, reusable panels to improve the trade-off between recognition accuracy and efficiency.

\begin{figure*}[t]
    \centering
    \includegraphics[width=\textwidth]{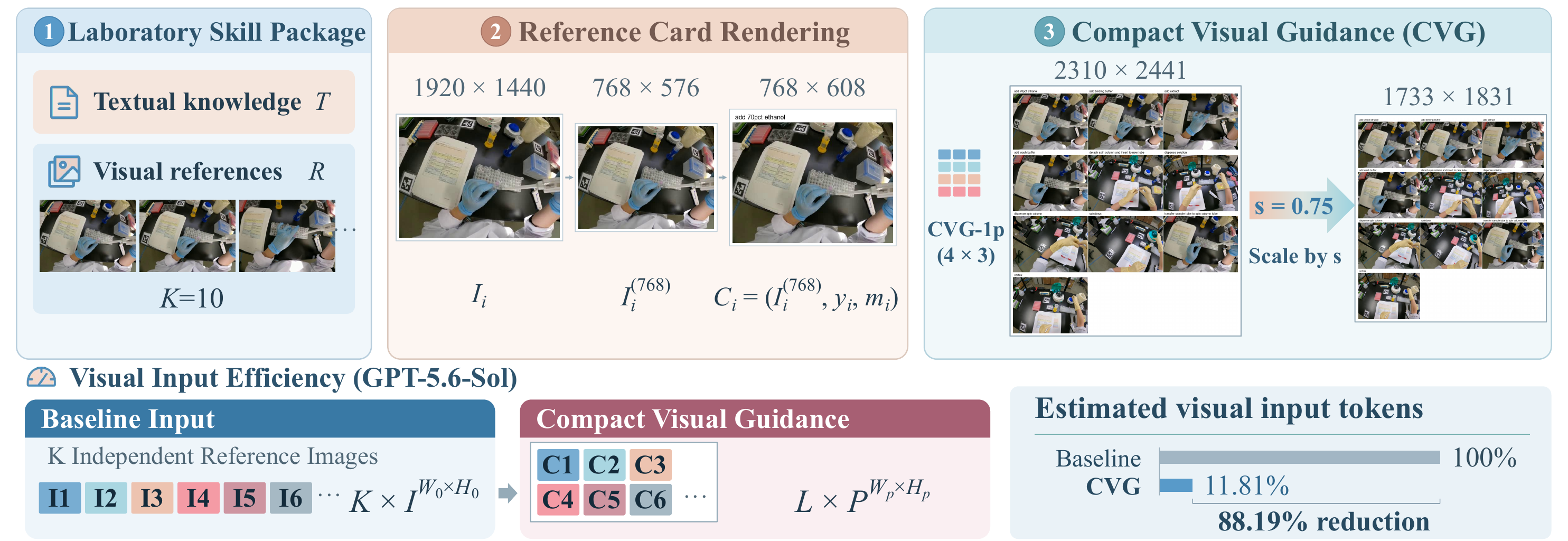}
    \caption{
        \textbf{Construction and visual-input efficiency of Compact Visual Guidance (CVG).}
        A laboratory skill combines textual knowledge with
        an ordered collection of labeled visual references.
        CVG standardizes reference images into uniform cards
        and organizes them into compact visual panels through
        deterministic packing and optional resolution scaling.
        The figure illustrates single-page packing (CVG-1P),
        while CVG also supports bounded pagination (CVG-B).
        The bottom compares estimated visual input tokens
        against independently supplied reference images,
        illustrating the potential savings from packing and scaling.
    }
    \label{fig:cvg_method}
\end{figure*}

\section{Methodology}
\label{sec:method}

\subsection{Laboratory Skill Package}
\label{subsec:skill_package}

A laboratory skill is defined as a reusable unit that organizes task-related knowledge and visual references for laboratory understanding tasks.
It consists of two components: textual knowledge and visual references.

The textual knowledge describes the laboratory operations covered by the skill.
For example, a pipetting skill may include descriptions of pipetting, reagent addition, and liquid transfer.
The visual references provide corresponding examples illustrating how these operations appear in laboratory settings.
We represent a skill as
\begin{equation}
\mathcal{S} = (T,\mathcal{R}),
\end{equation}
where \(T\) denotes the task-related textual knowledge
and \(\mathcal{R}=[C_i]_{i=1}^{K}\) is an ordered collection of \(K\) labeled visual reference cards,
each providing a concrete image-based example of a
laboratory operation or biological state.
Each reference card is defined as
\begin{equation}
C_i=(I_i,y_i,m_i),
\end{equation}
where \(I_i\) is the reference image, \(y_i\) is its corresponding label, and \(m_i\) denotes optional metadata, such as a step identifier, category, or temporal index.
Each card presents the reference image and its associated label in a consistent format.

\subsection{Compact Visual Reference Construction}
\label{subsec:panels}

Given the reference collection \(\mathcal{R}\) of a laboratory skill, we construct Compact Visual Guidance (CVG) to represent these references in one or more visual panel pages through compact layouts and optional downsampling.

Figure~\ref{fig:cvg_method} provides an overview of our laboratory
skill representation, CVG construction pipeline, and the resulting
reduction in visual input overhead.
We first standardize reference images according to the image dimensions of their respective datasets. For each dataset \(d\), we set a maximum side length \(D_{\max}\) based on the original image dimensions (e.g., 768 pixels). Each image is proportionally resized so that its longer side does not exceed this limit, while preserving its original aspect ratio. The resized image and its corresponding label are then combined into a reference card with uniform dimensions \(W_c^{(d)} \times H_c^{(d)}\).

To balance compactness and fine-grained detail visibility (as overly compact layouts may reduce the visibility of individual reference details), CVG supports two configurations: \textit{single-page packing (CVG-1P)} and \textit{bounded pagination (CVG-B)}. CVG-1P arranges all reference cards on a single page, whereas CVG-B divides the ordered reference collection into the minimum number of consecutive pages, distributing the cards as evenly as possible, with at most \(B\) cards per page. For example, with \(K=21\) and \(B=12\), CVG-1P packs all 21 cards onto one page, while CVG-B distributes them across two pages containing 11 and 10 cards, respectively.

Within each page, the cards are arranged in their original order using a row-major layout, with fixed white gaps between them. We select the grid layout whose canvas aspect ratio is closest to \(1\), breaking ties by fewer empty slots and then fewer columns.
Optionally, each resulting visual panel page can be uniformly resized using a scaling factor \(s \in (0,1]\) to further reduce its spatial dimensions.

\subsection{Skill-conditioned Laboratory Reasoning}
\label{subsec:reasoning}

At inference time, given a query observation $x$,
a question $Q$, and a set of candidate answers
$\mathcal{A}=\{a_1,\ldots,a_M\}$,
the model uses the laboratory skill
$\mathcal{S}_q=(T_q,\mathcal{R}_q)$
associated with the task.
The corresponding compact visual representation is then constructed as
\begin{equation}
\mathcal{G}_q =
\operatorname{CVG}(\mathcal{R}_q,B,s),
\end{equation}
where \(B\) specifies the maximum number of cards per page, \(s\) controls optional panel downsampling, and \(\mathcal{G}_q\) denotes the resulting collection of visual panel pages.
The model then predicts the answer conditioned on the query observation, question, candidate answers, and the selected skill's textual and visual references:
\begin{equation}
\hat{y} =
f_{\theta}(x,Q,\mathcal{A},T_q,\mathcal{G}_q),
\end{equation}
where \(f_{\theta}\) denotes the model and \(\hat{y}\in\mathcal{A}\) is the predicted answer
selected from the candidate set.

\subsection{Reducing Visual Input Cost with CVG}
\label{subsec:efficiency}

Providing reference images independently can incur substantial visual input overhead, particularly when multiple high-resolution images are supplied to a model.
As illustrated in Figure~\ref{fig:cvg_method}, CVG reduces this overhead through two complementary mechanisms: \textbf{reducing the number of independently supplied images through packing them into a panel page, and controlling their spatial dimensions through resolution scaling}.

To quantify this effect, we estimate visual input
tokens from image dimensions.
Let \(\Phi(W,H)\) denote the estimated visual token count for an image of size \(W\times H\).
The total visual input tokens for independently supplied reference images can be expressed as
\[
\hat{T}_{\mathrm{base}}
=
\sum_{i=1}^{K}\Phi(W_i,H_i),
\]
where \(K\) is the number of reference images. After CVG construction, the corresponding estimate becomes
\[
\hat{T}_{\mathrm{CVG}}
=
\sum_{j=1}^{L}\Phi(W_j^{\mathrm{final}},H_j^{\mathrm{final}}),
\]
where \(L\) is the number of resulting panel pages, and \(W_j^{\mathrm{final}}\) and \(H_j^{\mathrm{final}}\) denote their final spatial dimensions.
The estimated reduction is therefore
\[
\mathrm{Reduction}
=
1-
\frac{\hat{T}_{\mathrm{CVG}}}
{\hat{T}_{\mathrm{base}}}.
\]

We illustrate this comparison using ten FineBio~\cite{yagi2025finebio} reference images, each with an original resolution of \(1920\times1440\).
Under the GPT-5.6-Sol~\cite{openai_image_inputs} visual token estimation setting (32-pixel patches and a 1.2 token multiplier), independently supplying the ten images yields an estimated 32,400 visual input tokens.
In contrast, CVG-1P packs the ten references into a single panel of \(2310\times2441\).
Applying a further 25\% reduction in panel dimensions (\(s=0.75\)) produces a final resolution of approximately \(1733\times1831\), corresponding to an estimated 3,828 visual input tokens. This represents an estimated 88.19\% reduction compared with independent image input.
These estimates illustrate how CVG reduces visual input overhead by jointly controlling the number and spatial dimensions of the supplied images.

	\section{Experiments}
	\label{sec:experiments}

We first examine the recognition benefits and input costs
of labeled visual references compared with text-based skills.
We then evaluate CVG against separately supplied references
and existing skill-based methods in terms of recognition
accuracy, input-token usage, and latency.
Finally, we investigate how resolution scaling and
pagination affect recognition accuracy and input efficiency.

	\subsection{Experimental Setup}
	\label{sec:exp_setup}

\begin{figure*}[t]
    \centering
    \includegraphics[width=\textwidth]{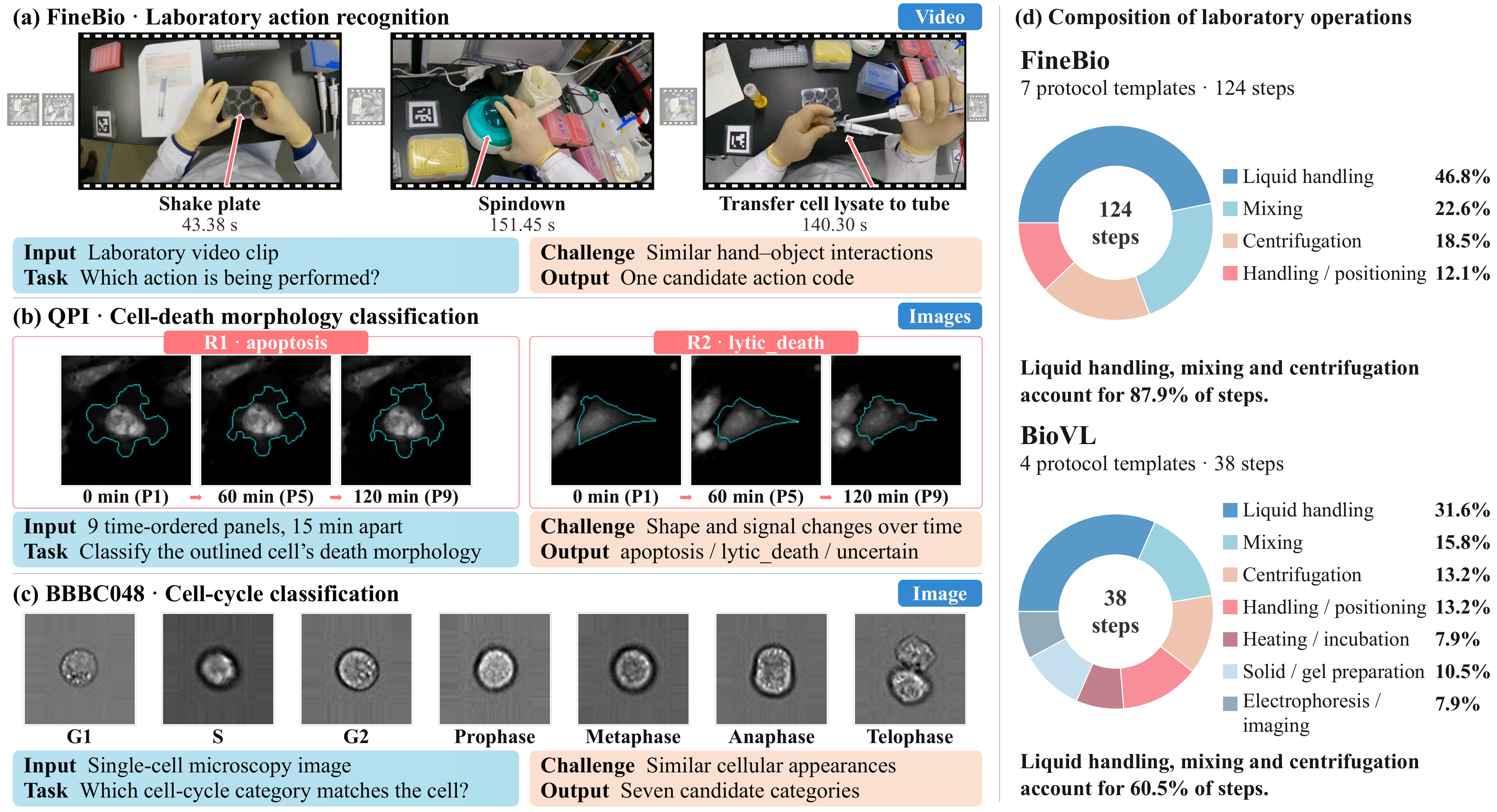}
    \caption{\textbf{Laboratory perception tasks and action composition.} Laboratory visual perception requires fine-grained,
domain-specific visual discrimination, while similar
operation types recur across experimental protocols.
    (a) Representative video frames for laboratory action recognition on FineBio.
    (b) Time-ordered QPI images illustrating cell-death morphology classification.
    (c) Representative single-cell images from the seven cell-cycle categories in BBBC048.
    (d) Composition of laboratory operations across 124 steps from seven FineBio protocol templates and 38 steps from four BioVL-QR protocol templates. Liquid handling, mixing, and centrifugation together account for 87.9\% and 60.5\% of steps, respectively.}
    \label{fig:tasks_main_overview}
\end{figure*}

\noindent\textbf{Tasks and Datasets.}
We evaluate Compact Visual Guidance on four datasets
covering two complementary laboratory perception tasks:
experimental operation recognition and cellular state
classification. These tasks involve fine-grained
recognition of laboratory actions, procedural stages,
and cellular morphology.

Our main evaluation includes 550 queries from seven
FineBio protocols, 81 queries from four BioVL-QR~\cite{nishimoto2025biovlqr} protocols,
109 QPI~\cite{vicar2020qpi} cell-death events, and 178 BBBC048~\cite{eulenberg2017reconstructing,
ljosa2012annotated} cells.
FineBio~\cite{yagi2025finebio} and BioVL-QR require identifying the current
laboratory action or procedural step.
QPI requires distinguishing apoptosis from lytic cell
death using nine temporally ordered observations of
the same cell~\cite{vicar2020qpi}, while BBBC048 involves classifying
single-cell images into seven cell-cycle
states~\cite{eulenberg2017reconstructing,ljosa2012annotated,bbbc048}.

\noindent\textbf{Models and Input Settings.}
We evaluate
\texttt{gemini-\allowbreak3.8-\allowbreak flash}~\cite{google2026gemini38flash},
\texttt{gpt-\allowbreak6-\allowbreak luna}~\cite{openai2026gpt6luna},
and \texttt{qwen3.8-\allowbreak flash}~\cite{alibaba2026qwen38flash}
on four benchmarks.
Fig.~\ref{fig:tasks_main_overview}(a--c)
shows representative tasks from FineBio, QPI,
and BBBC048.

For FineBio and BioVL-QR, Gemini and Qwen receive the query video directly,
whereas GPT receives up to 16 chronologically sampled frames
from the same clip.
QPI uses nine-frame temporal mosaics, and BBBC048 uses single-cell images.
Each request includes task instructions and, when applicable,
a fixed set of labeled references shared across queries
within each protocol or task.
QPI uses 18 reference images from six cells at three time points each;
BBBC048 uses 21 images, three per class.

\noindent\textbf{Reference Presentation.}
We compare four conditions: Baseline without visual
references, All References (F) with separate reference
images, CVG-1P with single-page packing, and CVG-B12
with bounded pagination ($B=12$).
All conditions use identical queries and basic task
instructions, while the three reference-based
conditions preserve the same references, labels,
and order.

\noindent\textbf{Evaluation Protocol and Metrics.}
All conditions are evaluated on the same query set.
We report the following metrics:
\textbf{Accuracy (Acc.)} measures the percentage of correctly
recognized queries, with unparseable outputs and ``uncertain''
responses on QPI counted as incorrect.
\textbf{Inference Input Tokens (Input.)} measures the mean
input-token count per query, summed across all inference stages,
including task instructions, query observations, visual references,
and intermediate text supplied to subsequent stages.

Additional details on data preparation, reference construction,
evaluation settings, and supplementary metrics are provided
in the appendix.
\subsection{The Value and Cost of Visual References}
\label{sec:motivation}

Laboratory perception often requires task-specific knowledge to
distinguish visually similar operations and subtle cellular
states~\cite{vicar2020qpi}.
Reusable skills offer a natural way to provide such knowledge to VLMs.
However, to what extent can text-based
skills improve fine-grained laboratory perception,
and do labeled visual references offer additional
recognition benefits?

To investigate this question, we construct three types of text-based
skills for comparison. \textbf{Domain Text (A)} provides procedural
knowledge and recognition rules derived from experimental protocols
or domain-specific resources. \textbf{Reference Descriptions (B)}
converts each labeled visual reference in the complete collection into
a textual description. \textbf{Discriminative Text (C)} summarizes
class characteristics, distinguishing features, and potential sources
of confusion from the same reference collection. We further compare
these three text-based skills against a \textbf{Baseline} that includes
only the query, basic task instructions, and candidate labels, as well
as \textbf{All References (F)}, which directly supplies the complete
set of labeled visual references.

\begin{table}[!ht]
\centering
\caption{\textbf{Recognition accuracy and input token usage
of textual skills and visual references.}
Results are obtained using \texttt{gemini-3.8-flash}
on BioVL-QR ($n=81$) and BBBC048 ($n=178$).
}

\label{tab:motivation_text_visual}
\CVGTable{tab:motivation_text_visual}{%
\fontsize{9}{10}\selectfont\renewcommand{\arraystretch}{1.0}\begin{tabular}{lrrrr}
\toprule
& \multicolumn{2}{c}{BioVL-QR} & \multicolumn{2}{c}{BBBC048}\\
\cmidrule(lr){2-3}\cmidrule(lr){4-5}
Condition & Acc. & Input. & Acc. & Input.\\
\midrule
Baseline & 55.56 & 2,517 & 28.65 & 1,249\\
A: Domain Text & 67.90 & 2,694 & 27.53 & 2,214\\
B: Reference Descriptions & 66.67 & 2,492 & 28.09 & 2,281\\
C: Discriminative Text & 62.96 & 2,909 & 29.78 & 2,576\\
\midrule
All References & \CVGBest{69.14} & 15,025 & \CVGBest{41.01} & 24,040\\
\bottomrule
\end{tabular}}
\end{table}

\noindent\textbf{Visual references provide recognition benefits beyond textual skills.}
As shown in Table~\ref{tab:motivation_text_visual},
All References achieves the highest accuracy on both
BioVL-QR (69.14\%) and BBBC048 (41.01\%),
outperforming the best textual conditions
(67.90\% and 29.78\%, respectively). The larger gain on BBBC048 suggests that visual references
provide discriminative cues not fully captured by textual skills.
However, supplying these references individually incurs
substantial input-token usage, motivating their more
efficient presentation.
\subsection{Main Results}
\label{sec:effectiveness}
\label{sec:main_results}
\begin{table*}[t]
\centering
\caption{\textbf{Recognition accuracy, input usage, and latency.}
Acc. is accuracy (\%), Input. is mean input tokens in thousands,
and Latency is median response time in seconds.
Bold and underlined accuracies denote the highest and second-highest
distinct values within each model--dataset block, respectively.
Ties share the same marking.}
\label{tab:main_results}

\begingroup
\fontsize{9}{10}\selectfont
\setlength{\tabcolsep}{2.5pt}
\renewcommand{\arraystretch}{1.00}

\newcommand{\tblmark}[1]{\rlap{\textsuperscript{#1}}}
\newcommand{\tblsecond}[1]{\underline{#1}}

\begin{tabularx}{\textwidth}{l*{12}{>{\raggedleft\arraybackslash}X}}
\toprule
& \multicolumn{3}{c}{\textbf{FineBio}
  {\normalfont\footnotesize ($n=550$)}}
& \multicolumn{3}{c}{\textbf{BioVL-QR}
  {\normalfont\footnotesize ($n=81$)}}
& \multicolumn{3}{c}{\textbf{QPI}
  {\normalfont\footnotesize ($n=109$)}}
& \multicolumn{3}{c}{\textbf{BBBC048}
  {\normalfont\footnotesize ($n=178$)}} \\
\cmidrule(lr){2-4}\cmidrule(lr){5-7}
\cmidrule(lr){8-10}\cmidrule(l){11-13}
\textbf{Method}
& Acc.$\uparrow$ & Input.$\downarrow$ & Latency$\downarrow$
& Acc.$\uparrow$ & Input.$\downarrow$ & Latency$\downarrow$
& Acc.$\uparrow$ & Input.$\downarrow$ & Latency$\downarrow$
& Acc.$\uparrow$ & Input.$\downarrow$ & Latency$\downarrow$ \\
\midrule

\rowcolor{mainmodel}
\multicolumn{13}{l}{\strut\textbf{\textit{Gemini 3.8 Flash}}} \\
Baseline
& 59.27 & 1.04 & 10.4
& 55.56 & 2.52 & 7.4
& 11.93 & 1.31 & 16.3
& 28.65 & 1.25 & 8.5 \\
All Ref
& \tblsecond{65.64} & 11.76 & 19.5
& 69.14 & 15.02 & 12.0
& 47.71 & 20.75 & 32.2
& \textbf{41.01} & 24.04 & 15.2 \\
\rowcolor{maincvg}
\textcolor{mainaccent}{CVG-1P}
& \textbf{67.45} & 2.16 & 17.4
& \textbf{80.25} & 3.20 & 12.9
& \tblsecond{49.54} & 2.39 & 31.9
& 32.58 & 2.34 & 14.0 \\
\rowcolor{maincvg}
\textcolor{mainaccent}{CVG-B12}
& \textbf{67.45}\tblmark{$\dagger$} & 2.16 & 17.4
& \tblsecond{76.54} & 3.70 & 12.7
& \textbf{57.80} & 3.48 & 36.6
& \tblsecond{34.27} & 3.42 & 37.0 \\

\addlinespace[4pt]
\rowcolor{mainmodel}
\multicolumn{13}{l}{\strut\textbf{\textit{GPT-6-Luna}}} \\
Baseline
& 41.45 & 3.58 & 12.5
& 41.98 & 3.00 & 14.6
& 29.36 & 0.97 & 19.8
& 23.60 & 0.23 & 5.8 \\
All Ref
& \textbf{48.55} & 6.43 & 14.6
& 43.21 & 131.00 & 22.7
& \tblsecond{58.72} & 2.71 & 35.1
& \tblsecond{29.78} & 1.47 & 9.1 \\
\rowcolor{maincvg}
\textcolor{mainaccent}{CVG-1P}
& \tblsecond{42.36} & 4.18 & 14.5
& \tblsecond{45.68} & 3.54 & 24.8
& 56.88 & 1.63 & 12.8
& 29.21 & 0.86 & 9.1 \\
\rowcolor{maincvg}
\textcolor{mainaccent}{CVG-B12}
& \tblsecond{42.36}\tblmark{$\dagger$} & 4.18 & 14.5
& \textbf{55.56} & 3.52 & 15.5
& \textbf{65.14} & 1.93 & 6.0
& \textbf{34.27} & 1.24 & 4.6 \\

\addlinespace[4pt]
\rowcolor{mainmodel}
\multicolumn{13}{l}{\strut\textbf{\textit{Qwen3.8-Flash}}} \\
Baseline
& 32.36 & 2.76 & 2.9
& 50.62 & 4.60 & 4.0
& 27.52 & 0.85 & 12.0
& 28.09 & 0.24 & 2.7 \\
All Ref
& \textbf{43.45} & 4.74 & 7.7
& \textbf{66.67} & 6.55 & 8.1
& \textbf{52.29} & 2.33 & 34.6
& \tblsecond{32.58} & 1.80 & 18.4 \\
\rowcolor{maincvg}
\textcolor{mainaccent}{CVG-1P}
& \tblsecond{38.91} & 4.44 & 7.2
& \tblsecond{62.96} & 6.16 & 8.2
& \tblsecond{49.54} & 1.41 & 26.5
& \textbf{33.71} & 0.75 & 13.1 \\
\rowcolor{maincvg}
\textcolor{mainaccent}{CVG-B12}
& \tblsecond{38.91}\tblmark{$\dagger$} & 4.44 & 7.2
& \tblsecond{62.96} & 6.04 & 10.0
& 33.94 & 1.87 & 30.9
& 29.78 & 1.21 & 18.0 \\
\bottomrule
\end{tabularx}
\endgroup

\par\smallskip
\begin{minipage}{\textwidth}
\footnotesize
$\uparrow$ indicates higher is better;
$\downarrow$ indicates lower is better.
$^{\dagger}$ For FineBio, each protocol's reference set fits
on one page, so CVG-1P and CVG-B12 share the same presentation
and predictions.
\end{minipage}
\end{table*}

We investigate this trade-off by evaluating whether compact reference presentation can reduce input cost while maintaining recognition performance. Table~\ref{tab:main_results} compares CVG-1P and CVG-B12
with All References (F) and the no-reference baseline
(Baseline).
Figure~\ref{fig:skill_two_panels_total} additionally compares
CVG with skill-based methods.

\noindent\textbf{Recognition accuracy and input efficiency.}
Both CVG configurations reduce input tokens relative
to F: by 6.0\%--97.3\% for CVG-1P and
6.4\%--97.3\% for CVG-B12.
They achieve higher accuracy in five and six of
twelve model--dataset comparisons, respectively.
On Gemini BioVL-QR, CVG-1P improves accuracy from
69.14\% to 80.25\% with 78.7\% fewer input tokens.
On Gemini QPI, CVG-B12 improves accuracy from
47.71\% to 57.80\% while reducing input tokens
by 83.2\%. These results show that reorganizing the same visual
references can improve both recognition accuracy
and input efficiency.

\begin{figure*}[t]
\centering
\includegraphics[width=\textwidth]{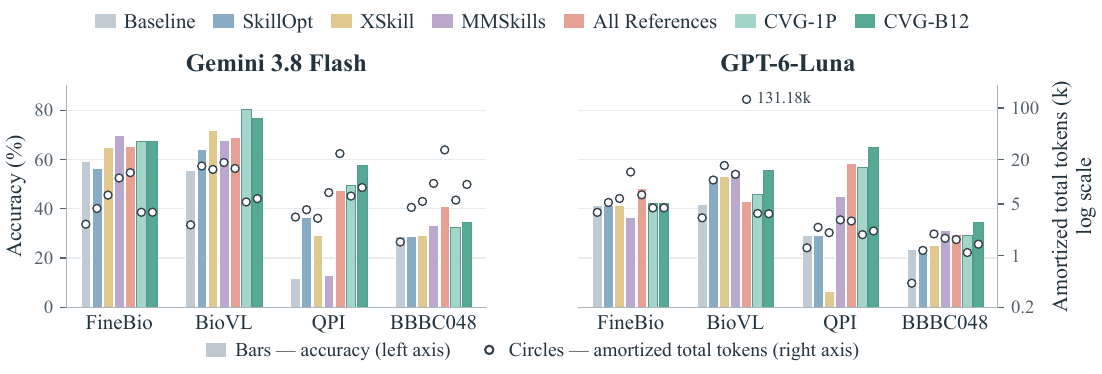}
\caption{\textbf{Recognition accuracy and amortized API token usage.}
Bars show accuracy (left axis); white circles show
$T_{\mathrm{build}}/N+\overline{T}_{\mathrm{infer}}$ (right axis).
$N$ counts unique queries: FineBio 550, BioVL-QR 81, QPI 109, and BBBC048 178.
Token totals include skill construction and all inference stages,
including outputs and thinking counted once. }
\label{fig:skill_two_panels_total}
\end{figure*}

\noindent\textbf{Comparison with skill-based methods.}
CVG achieves competitive recognition performance
against existing skill-based methods, despite using
only basic textual instructions.
On Gemini BioVL-QR, CVG-1P outperforms XSkill~\cite{pmlr-v306-jiang26aq}
(80.25\% vs.\ 72.02\%) with fewer input tokens
(3,198 vs.\ 3,818).
On QPI, CVG-B12 outperforms the strongest reported
skill-based baselines for both Gemini
(57.80\% vs.\ 36.70\%, SkillOpt~\cite{yang2026skillopt}) and GPT-6-Luna
(65.14\% vs.\ 44.95\%, MMSkills).
Table~\ref{tab:main_results} reports query-time input
tokens only. SkillOpt and XSkill additionally incur
query-independent skill-construction costs.
Detailed accounting, including reported reasoning
tokens and calls, is provided in the appendix.

\noindent\textbf{Model-dependent shifts in class predictions.}
We further analyze class prediction frequencies
under All References (F) and single-page CVG
on 550 FineBio queries.

In the Qwen experiments, switching to single-page CVG
reduces predictions of the first reference class in
six of seven protocols, with the remaining protocol unchanged.
For example, on P03, predictions of ``adding 70\% ethanol''
decrease from 18 to 5, while predictions of ``adding magnetic
beads'' increase from 2 to 23.
GPT-6-Luna exhibits a different pattern: predictions
of ``pipetting'' on P03 increase from 33 to 62,
compared with 19 ground-truth instances.
In contrast, Gemini predicts this class 11 times
under both presentations.

\noindent\textbf{Effect of bounded pagination.}
Across the nine model--dataset settings requiring multiple
pages, CVG-B12 achieves higher accuracy than CVG-1P in five.
On QPI, pagination improves accuracy from 49.54\% to
57.80\% for Gemini and from 56.88\% to 65.14\%
for GPT-6-Luna, but reduces accuracy from 49.54\%
to 33.94\% for Qwen.
However, CVG-1P performs better on Gemini BioVL-QR
(80.25\% vs.\ 76.54\%).
Thus, the benefits of pagination depend on the
task and model.

\subsection{Sensitivity to reference downsampling}
\label{sec:reference_downsampling}

We examine how reference-page downsampling affects
recognition accuracy and input cost.
Using GPT-6-Luna, we downsample CVG-1P and CVG-B12
pages with Lanczos resampling while keeping all other
inputs fixed. The scale $s$ denotes the retained fraction
of page width and height.

\begin{figure*}[t]
    \centering
    \includegraphics[width=\textwidth]{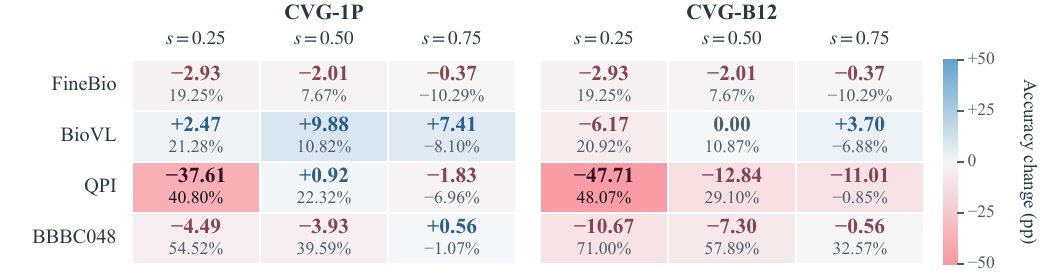}
   \caption{\textbf{Sensitivity to reference-page downsampling
on GPT-6-Luna.}
Each cell reports the accuracy change in percentage points
(upper, bold) and input-token savings in percent (lower),
relative to the corresponding CVG configuration with each
page's longer side capped at 768 pixels while preserving
its aspect ratio.
A native page of $W\times H$ pixels is downsampled to
approximately $(sW)\times(sH)$ pixels.
Color encodes accuracy change on a shared symmetric scale,
with blue indicating increases and coral indicating decreases.
Negative savings indicate increased input usage.}
    \label{fig:scale_vs_main_cvg}
\end{figure*}

Figure~\ref{fig:scale_vs_main_cvg} compares fixed page scales with the corresponding
main-experiment CVG configurations using a 768-pixel
per-page long-edge cap.
At $s=0.50$, CVG-1P reduces input-token usage by 10.82\%
on BioVL-QR and 22.32\% on QPI, while increasing accuracy
by 9.88 and 0.92 percentage points, respectively.
However, stronger downsampling ($s=0.25$) substantially
reduces accuracy on several tasks, with QPI losing
over 35 percentage points under both layouts.
These results suggest that reference resolution provides
an additional accuracy-efficiency trade-off, with
task-dependent tolerance to downsampling.

We further compare CVG-B12 with individually submitted
references at matched card resolution.
CVG-B12 achieves higher observed accuracy on both
QPI and BBBC048, with slightly higher input-token usage.
These results suggest that reference presentation
can affect recognition beyond resolution differences.

\subsection{Does Finer Pagination Always Help?}
\label{sec:page_allocation_scaling}

With fixed references and rendering scales
($s=1$ for Gemini and $s=0.75$ for GPT),
we examine whether finer pagination consistently improves
recognition accuracy (Table~\ref{tab:pagination_models}).
For Gemini, two pages perform best on both datasets.
On QPI, Gemini accuracy increases from 49.54\% with
one page to 57.80\% with two pages.
Further pagination reduces accuracy to 52.29\% and
41.28\% with three and six pages, respectively,
while increasing input-token usage.

GPT shows a different trend on QPI, reaching
67.89\% with six pages.
On BBBC048, however, two pages perform best for
both models, and further pagination reduces accuracy. The two-page setting induced by $B=12$
achieves the highest observed accuracy in three
of four settings, supporting its use as a
practical shared default.

\textbf{Finer pagination does not necessarily improve
recognition accuracy, as its benefits depend on the
model and task.} Additional pagination experiments with larger reference
sets are provided in the appendix.

\begin{table}[t]
    \centering
    \caption{\textbf{Pagination with fixed references.}
    QPI uses 109 queries and 18 references;
    BBBC048 uses 178 queries and 21 references.
    Acc. is accuracy (\%), and Input. is mean input
    tokens in thousands.
    Gemini uses $s=1$ and GPT uses $s=0.75$.
   }
    \label{tab:pagination_models}

    \begingroup
    \small
    \setlength{\tabcolsep}{2.5pt}
    \renewcommand{\arraystretch}{1.12}

    \CVGTable{tab:pagination_models}{%
    \renewcommand{\arraystretch}{1.0}\begin{tabular*}{\columnwidth}{
        @{\extracolsep{\fill}}lcrrrr@{}
    }
        \toprule
        & & \multicolumn{2}{c}{QPI}
          & \multicolumn{2}{c}{BBBC048} \\
        \cmidrule(lr){3-4}
        \cmidrule(l){5-6}
        Model & Pages & Acc. & Input. & Acc. & Input. \\
        \midrule

        Gemini & 1
        & 49.54 & 2.394
        & 32.58 & 2.340 \\

        & 2
        & \CVGBest{57.80} & 3.476
        & \CVGBest{34.27} & 3.415 \\

        & 3
        & 52.29 & 4.525
        & 33.15 & 5.066 \\

        & 6
        & 41.28 & 8.277
        & 29.21 & 8.049 \\

        \midrule

        GPT & 1
        & 55.05 & 1.743
        & 29.78 & 0.873 \\

        & 2
        & 54.13 & 1.945
        & \CVGBest{33.71} & 0.833 \\

        & 3
        & 61.47 & 1.701
        & 29.21 & 0.944 \\

        & 6
        & \CVGBest{67.89} & 2.019
        & 28.65 & 0.887 \\

        \bottomrule
    \end{tabular*}%
    }

    \endgroup
\end{table}

	\section{Discussion}
	\label{sec:discussion}
\subsection{Model-dependent presentation sensitivity.}
Beyond recognition accuracy and input efficiency,
our analysis reveals that compact reference presentation
can substantially alter class-choice patterns.
The direction and magnitude of these changes vary
across models. On Qwen, CVG-B12 reduces input-token usage but yields
lower accuracy than All References on all four datasets,
highlighting the potential accuracy cost of compact
presentation. These findings motivate model- and task-specific
evaluation of reference presentations to balance
input efficiency and recognition performance.

An additional dot-pattern probe in the appendix
reveals spatial sensitivity under simplified
visual content.
The top-minus-bottom-row accuracy gap is 47.5 percentage points
for Qwen and 17.5 for GPT-6-Luna, while Gemini correctly matches
159 of 160 trials.

\subsection{Fine-grained visual details.}
Compact reference presentation may affect the reporting
of subtle visual details despite retaining all reference images.
To examine this effect, we ask Gemini to describe the same
21 BBBC048 references under All References, CVG-1P,
and CVG-B12.
Each condition is repeated three times using identical
description instructions.
We examine whether the model explicitly describes and
correctly locates local features verified against the
original images.

\textbf{Pagination may improve the reporting of some local details,
but omissions remain.}
A right-side bright spot in one reference is reported
in 3/3, 1/3, and 3/3 runs under the three conditions,
respectively.
Bright flecks on the right side of another reference
are reported in 3/3 runs under All References but
in 0/3 runs under either CVG configuration.
Further details are provided in
the appendix.

	\section{Conclusion}
	\label{sec:conclusion}
We presented \textbf{Compact Visual Guidance (CVG)}, a simple, training-free approach to improving the input efficiency of reusable multimodal skills for laboratory perception. CVG organizes a fixed collection of labeled visual references into compact single-page or bounded-page representations while preserving reference identities, labels, and order. Across three VLMs and four laboratory perception benchmarks, both CVG configurations reduce input-token usage in all twelve model--dataset comparisons, with bounded-page CVG achieving higher recognition accuracy in six. While our approach does not enhance the intrinsic
understanding capabilities of the underlying VLMs,
it provides an effective way to improve the input
efficiency of multimodal skills simply by optimizing
how visual references are presented.

\noindent\textbf{Limitations and future work.}
We primarily evaluate CVG on laboratory visual
perception tasks, and its effectiveness in other
tasks and application domains remains unexplored.
Future work will investigate the generalizability
of CVG to broader visual tasks and their
task-specific requirements for visual reference
presentation.

\FloatBarrier\par\medskip
\noindent\textbf{Image credits.}
Selected images from FineBio~\cite{yagi2025finebio},
\href{https://doi.org/10.5281/zenodo.14703910}{BioVL-QR} by Kyoto University and Nishimoto et al.~\cite{nishimoto2025biovlqr}
(\href{https://creativecommons.org/licenses/by-nc-sa/4.0/}{CC BY-NC-SA 4.0}),
\href{https://doi.org/10.5281/zenodo.2601562}{QPI} by Vicar et al.~\cite{vicar2020qpi}
(\href{https://creativecommons.org/licenses/by/4.0/}{CC BY 4.0}),
and \href{https://bbbc.broadinstitute.org/BBBC048}{BBBC048} by Andrew Filby~\cite{bbbc048,eulenberg2017reconstructing,ljosa2012annotated}
(\href{https://creativecommons.org/licenses/by-nc-sa/3.0/}{CC BY-NC-SA 3.0}).
Images were resized, annotated or grouped in panels. Each source's license applies.
\par

\section*{LLM Usage Statement}
We used GPT-6 Astra (via Codex) to assist with data analysis scripts, LaTeX formatting, and manuscript revision. All evaluated vision--language models were kept frozen throughout the experiments. All reported recognition results, input-token measurements, and latency statistics were obtained from the experimental pipelines described in the paper. The authors take full responsibility for the experimental methodology, reported results, and scientific content.

\FloatBarrier
\endgroup
{
    \linespread{1.074}\normalsize\selectfont
    \setlength{\bibsep}{5.35pt plus .6pt minus .3pt}
    \bibliographystyle{ieeenat_fullname}
		\bibliography{main}

	}
	\flushcolsend
    \clearpage
    \raggedcolsend
    \newcommand{\capp}[2]{\captionsetup{hypcap=false}\captionof{#1}{#2}}

\newcommand{\tb}{\small\setlength{\tabcolsep}{3pt}\renewcommand{\arraystretch}{1.09}}

\newcommand{\para}[1]{\par\Needspace{2.5\baselineskip}\smallskip\noindent\textbf{#1}\enspace\ignorespaces}

\makeatletter\let\tableinput\@@input\makeatother

\clubpenalty=10000
\widowpenalty=10000

\raggedbottom

\onecolumn
\begingroup
\def\twocolumn[#1]{\noindent\begin{minipage}{\textwidth}#1\end{minipage}\par}
\maketitlesupplementary
\endgroup

\appendix
\setcounter{figure}{0}
\setcounter{table}{0}
\renewcommand{\theHfigure}{supp.\arabic{figure}}
\renewcommand{\theHtable}{supp.\arabic{table}}
\makeatletter
\let\savedAddToContents\addtocontents
\def\addtocontents#1#2{\def\destext{#1}\def\tocext{toc}%
  \ifx\destext\tocext\savedAddToContents{sat}{#2}%
  \else\savedAddToContents{#1}{#2}\fi}
\makeatother

\renewcommand{\thetable}{S\arabic{table}}

\renewcommand{\thefigure}{S\arabic{figure}}

\noindent\textbf{CVG and its two configurations.}
As illustrated in Fig.~1 and defined in Sec.~3.2 of the
main paper, Compact Visual Guidance (CVG) organizes
a fixed set of ordered, labeled visual references into
compact pages constructed once per skill and reused
across queries.
CVG-1P and CVG-B12 are two configurations of the same
method: the former packs all references into one page,
while the latter limits each page to at most 12 cards.
Both preserve all reference identities, labels, and
reading order.
Comparisons with All Ref in main Table~2 evaluate
the accuracy--token trade-off of compact reference
presentation, whereas comparisons between CVG-1P
and CVG-B12 examine the effect of pagination within CVG.

\par\medskip

\noindent
Section~A compares the guidance and predictions of four skills on two queries, one about reagent identity and one about cell death, and illustrates the prompts used for recognition and skill construction.
Section~B compares GPT-6-Luna's recognition with and without task-specific text added to CVG and explains how we count tokens for skill construction and inference.
Section~C presents exploratory experiments on visual reference use and model behavior. It examines how compact references support cross-image evidence linking (C.1), how alternative spatial layouts affect recognition (C.2), the limitations of compact references in preserving fine-grained details and the potential of ROI supplementation (C.3), and model-specific positional biases under controlled matching (C.4).
Section~D documents the evaluation data and protocols, compares reference-set sizes and page layouts, and reports class-wise recall on BBBC048 and both response coverage and accuracy among answered queries on QPI.
\par

\begingroup

\renewcommand{\contentsname}{Appendix contents}

\setcounter{tocdepth}{3}

\makeatletter

\renewcommand*{\l@section}{\@dottedtocline{1}{0em}{1.5em}}

\makeatother

\begingroup\setlength{\parskip}{1.5pt}\makeatletter
\let\savedStartToc\@starttoc
\def\@starttoc#1{\savedStartToc{sat}}
\tableofcontents\makeatother\endgroup

\endgroup

\noindent\textbf{Guide to the main paper.}
For Sec.~4.1, see the prompts in Sec.~\ref{sec:prompts}, the cohorts and rendering settings in Secs.~\ref{sec:provenance} and~\ref{sec:algo}, and the cell-level results in Secs.~\ref{sec:bbbcclasses} and~\ref{sec:qpianswers}.
For Sec.~4.3, see the skill protocols in Sec.~\ref{sec:skills} and the token accounting in Table~\ref{tab:costs}.
The larger reference banks discussed in Sec.~4.5 appear in Sec.~\ref{sec:banksizes}.
The position and visual-detail probes discussed in Secs.~5.1 and~5.2 appear in Secs.~\ref{sec:dotprobe} and~\ref{sec:finedetail}, respectively.

\clearpage
\section{Skill Examples and Prompts}\label{sec:examples}

\subsection{Comparing four skills on two recognition queries}\label{sec:cases}
Figures~\ref{fig:appendix_biovl_skill_content} and~\ref{fig:appendix_qpi_skill_content} show two queries on which CVG predicts the correct label. Within each figure, all four methods use Gemini~3.8 Flash and the same query. The left column pairs the query and its ground truth with the CVG reference pages. The right column shows the guidance and prediction for XSkill, SkillOpt, and MMSkills. Figure~4 of the main paper reports accuracy over the full evaluation sets.

\noindent\begin{minipage}{\linewidth}
  \centering
  \includegraphics[width=\linewidth,height=.76\textheight,keepaspectratio]{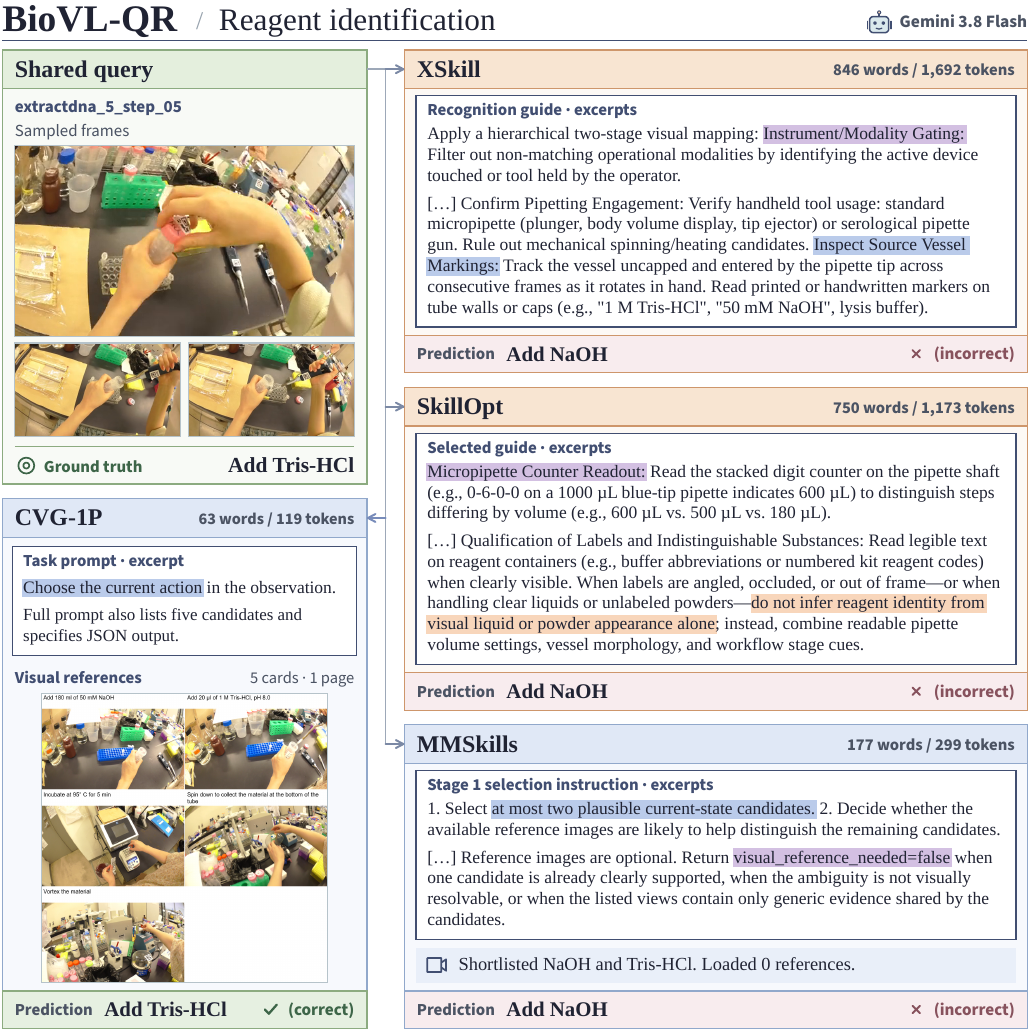}
   \capp{figure}{\textbf{Skill content and predictions for reagent identification
on BioVL-QR (Gemini 3.8 Flash).}
For the same query clip, CVG-1P correctly predicts Tris-HCl addition
using five labeled reference cards on one page.
XSkill, SkillOpt, and MMSkills predict NaOH addition.
MMSkills shortlisted both reagents and requested no visual references.
Word and token counts cover the full text named in each panel.
Tokens are text-only estimates from the Gemma~3 tokenizer and exclude
visual inputs. For MMSkills, the counts cover only the stage~1 selection
instruction. Bracketed ellipses mark omitted text.}
  \label{fig:appendix_biovl_skill_content}
\end{minipage}\par

\clearpage

\para{From reagent identity to cell morphology.}
In the BioVL-QR clip, identifying the action requires distinguishing between two reagents. The QPI example in Fig.~\ref{fig:appendix_qpi_skill_content} asks how an individual cell changes over time. The query panel displays three of its nine time points. On the CVG pages, each card header identifies a reference cell and time point, so observations of the same reference cell can be followed across cards.
\par\medskip

\noindent\begin{minipage}{\linewidth}
  \centering
  \includegraphics[width=\linewidth,height=.78\textheight,keepaspectratio]{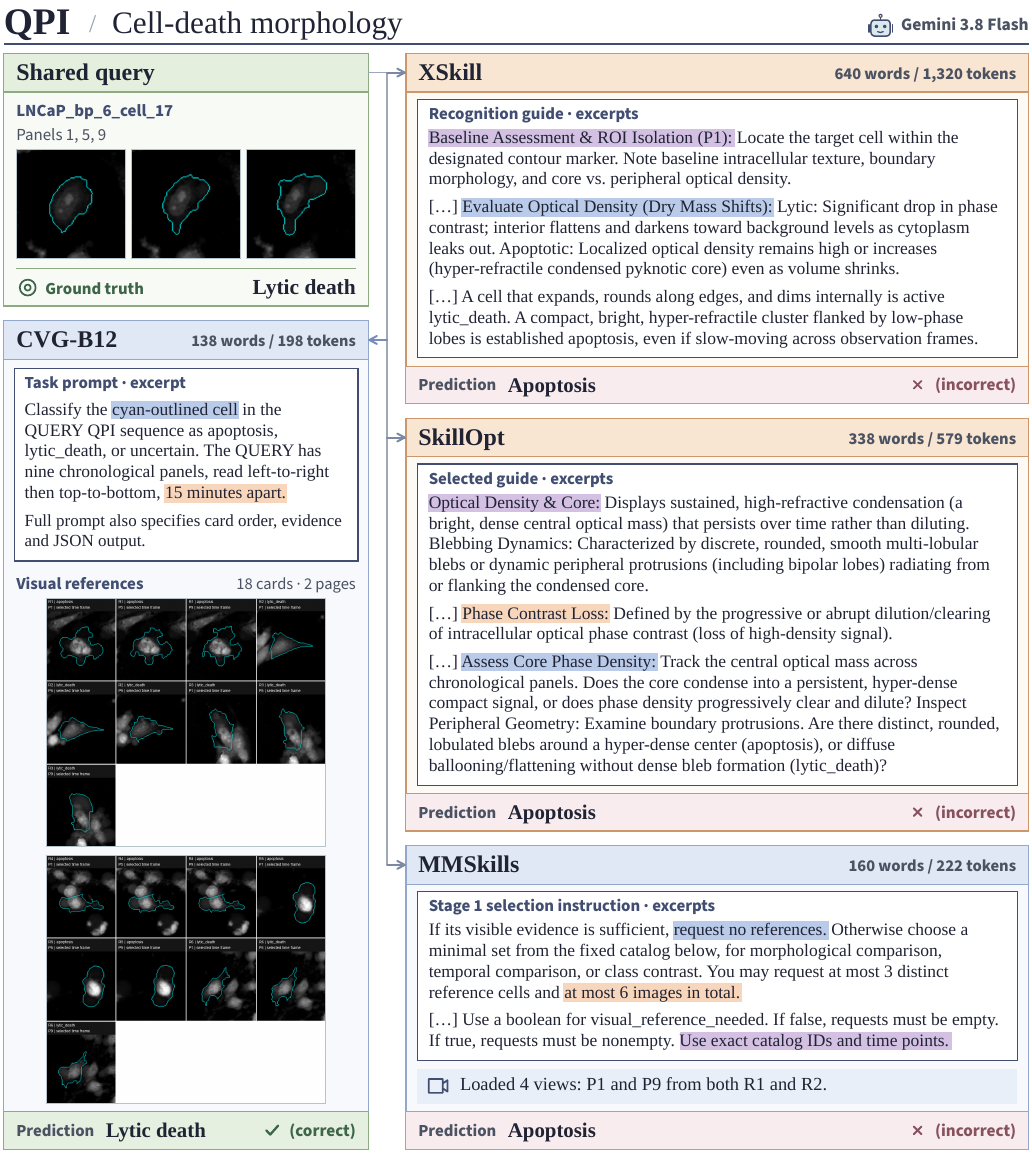}
  \capp{figure}{\textbf{Skill content and predictions for cell-death recognition
on QPI (Gemini 3.8 Flash).}
The query contains nine observations taken 15 minutes apart.
The figure shows observations 1, 5, and 9, with the target cell outlined
in cyan. CVG-B12 correctly predicts lytic death using 18 labeled reference
cards on two pages. XSkill, SkillOpt, and MMSkills predict apoptosis.
MMSkills requested four views from two reference cells.
Word and token counts cover the full text named in each panel.
Tokens are text-only estimates from the Gemma~3 tokenizer and exclude
visual inputs. For MMSkills, the counts cover only the stage~1 selection
instruction. Bracketed ellipses mark omitted text.}
  \label{fig:appendix_qpi_skill_content}
\end{minipage}\par

\clearpage

\para{Which reference images reach the classifier?}
Figure~\ref{fig:appendix_mmskills_stages} follows the MMSkills prediction for the same QPI cell shown in Fig.~\ref{fig:appendix_qpi_skill_content}. The first request selects the earliest and latest views of two reference cells. The second request receives those four images along with the query sequence. CVG supplies the same reference pages for every QPI query. In MMSkills, the first request determines which images the second request can use.
\par\medskip

\noindent\begin{minipage}{\linewidth}
  \centering
  \includegraphics[width=\textwidth]{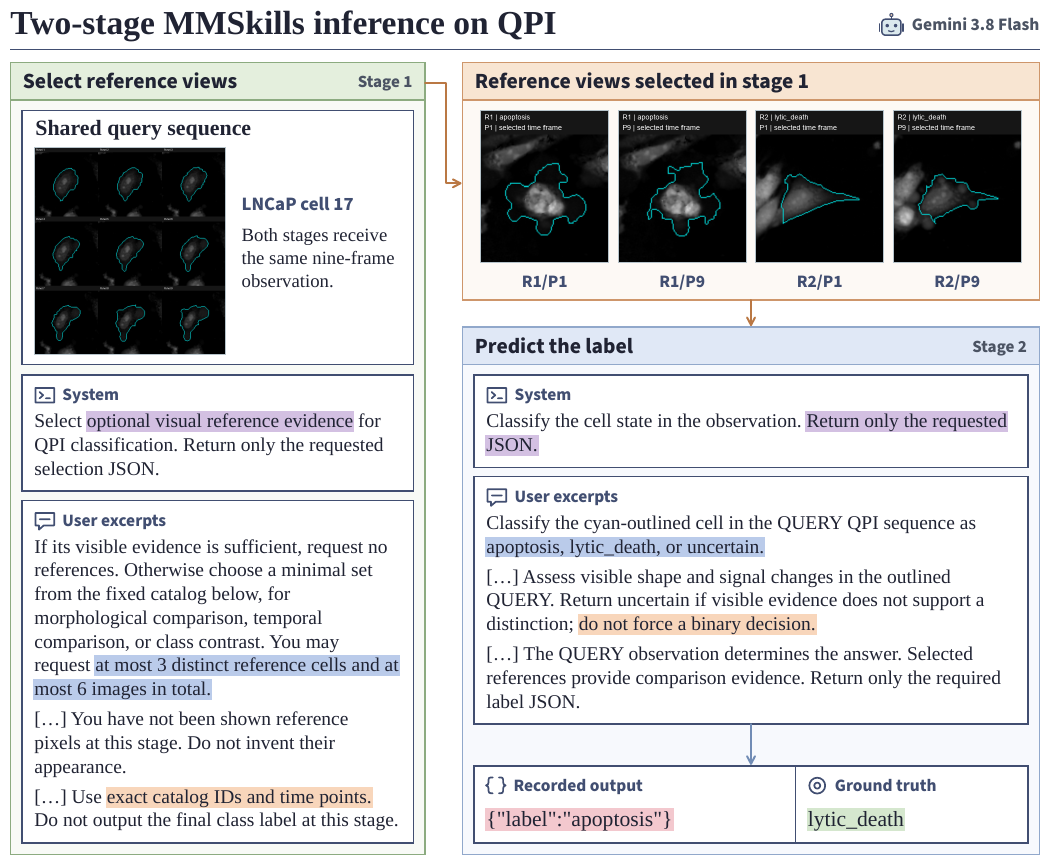}
 \capp{figure}{\textbf{Two-stage MMSkills inference on a QPI query using Gemini 3.8 Flash.}
Stage 1 receives the nine-frame query sequence and a text catalog describing six reference cells, without access to their image pixels, and selects reference views for morphological or temporal comparison.
Stage 2 receives the same query, the selection decision, and the four selected reference views to predict the cell-death class.
The example shows an incorrect prediction (apoptosis) against the ground-truth label (lytic death).
Bracketed ellipses indicate omitted portions of the original prompts.}
  \label{fig:appendix_mmskills_stages}
\end{minipage}\par

\par\medskip
\subsection{Recognition and skill-construction prompts}\label{sec:prompts}
\subsubsection{Reading the query and its references}
Figure~\ref{fig:appendix_main_recognition} places the action and cell-state prompts side by side. For FineBio and BioVL-QR, the model chooses among actions defined by the protocol. For QPI, the model follows one outlined cell through a chronological sequence. On BBBC048, a card's position on a reference page carries no class meaning. These instructions establish how the model should read the evidence supplied with each query.
\clearpage

\noindent\begin{minipage}{\linewidth}
  \centering
  \includegraphics[width=\linewidth,height=.83\textheight,keepaspectratio]{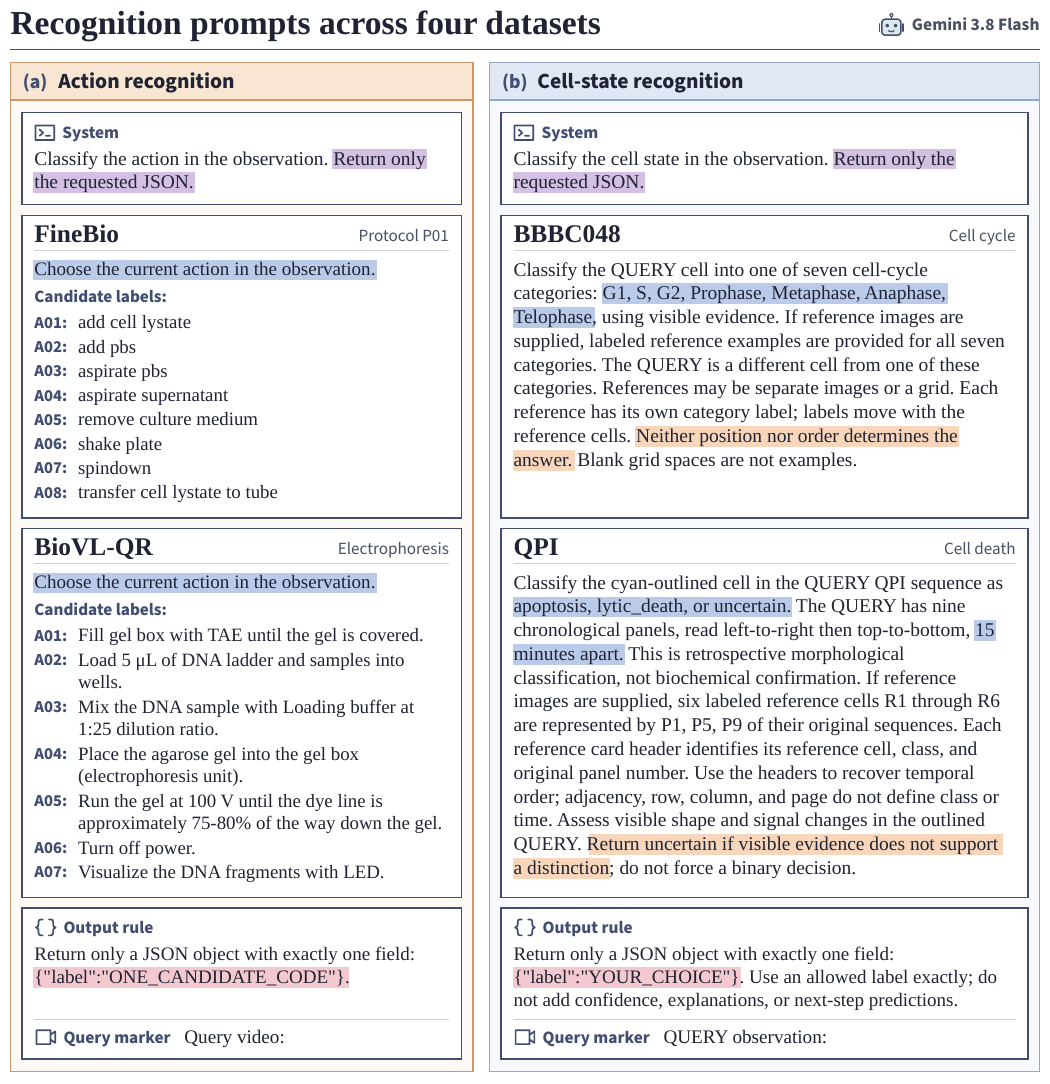}
 \par\medskip\captionsetup{font=normalsize,skip=10pt}
 \capp{figure}{\textbf{Recognition prompts for four laboratory perception datasets using Gemini 3.8 Flash.}
(a) Action recognition on FineBio and BioVL-QR, sharing a system instruction and JSON output rule while using dataset-specific candidate action labels.
(b) Cell-state recognition on BBBC048 and QPI, with task-specific classification instructions and visual evidence constraints.
The prompts specify how to interpret the query and labeled references, including position-independent reference use for BBBC048 and chronological interpretation with an uncertainty option for QPI.
Dataset-specific user instructions, candidate labels, output formats, and query markers are shown. Highlighted text emphasizes key task constraints. }
  \label{fig:appendix_main_recognition}
\end{minipage}\par

\clearpage
\subsubsection{Building and applying textual skills}\label{sec:textskills}

Main Table~1 compares three ways of writing a reusable text guide. Figure~\ref{fig:appendix_abc_construction} shows what the builder receives for BBBC048 and what it must produce. Each guide is prepared once per protocol or task, without access to evaluation queries or their answers.
\para{A. Domain Text.} Protocol or domain materials supply the recognition rules. For example, the BBBC048 guide distinguishes features visible in grayscale from the staining information used to annotate G1.
\par\medskip
\para{B. Reference Descriptions.} The builder receives the complete labeled bank and describes each card in order. Its entry for BBBC048 R01 (Prophase) reports a dark halo and bright granular interior, with individual chromosomes difficult to trace.
\par\medskip
\para{C. Discriminative Text.} From the same bank, the builder summarizes class features, within-class variation and overlap. Its G1 entry notes that a mottled interior and dark perimeter recur in other classes and the bright spot varies across the three G1 examples.
\par\bigskip

\noindent\begin{minipage}{\linewidth}
  \centering
  \includegraphics[width=1.0\linewidth]{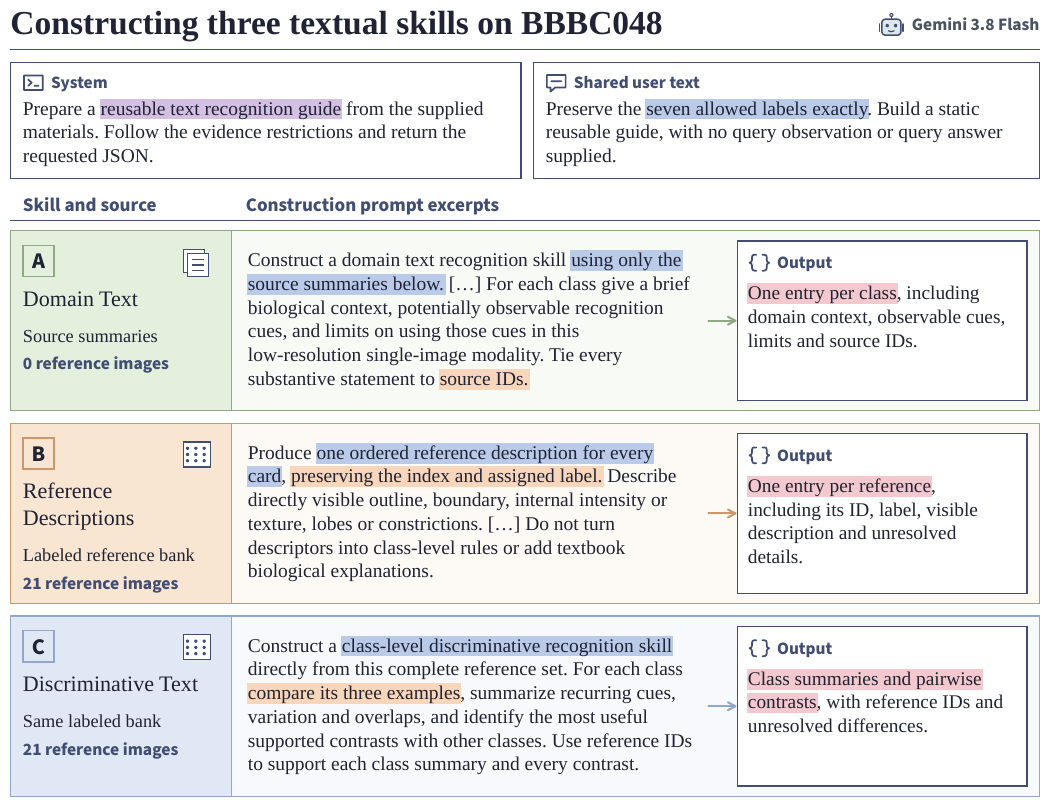}
  \capp{figure}{\textbf{Construction prompts and output structures for three textual skills on BBBC048.}
All skills are generated using Gemini 3.8 Flash under shared instructions to preserve the seven class labels and produce static reusable guides without access to evaluation queries or answers.
(A) Domain Text uses only domain-source summaries, without visual references.
(B) Reference Descriptions generates an ordered, label-preserving description for each of the 21 reference images.
(C) Discriminative Text uses the same 21 labeled images to derive class-level visual cues, within-class variations, and pairwise class contrasts.
The right-hand boxes summarize the requested output structures.
Bracketed ellipses indicate omitted portions of the original prompts, while highlighted phrases emphasize key construction constraints.}
  \label{fig:appendix_abc_construction}
\end{minipage}\par

\clearpage
\para{Using the frozen guide.} Figure~\ref{fig:appendix_bbbc_recognition} shows where the completed guide enters a recognition request. The query and candidate labels stay fixed across the three text conditions. The BBBC048 system message reads \emph{Classify the supplied laboratory observation using the candidate labels and available evidence. Return only the requested JSON object.} The output is a single \texttt{label} field. BioVL-QR uses a protocol-specific candidate code.
\par\smallskip
\para{Comparison scope.} Gemini evaluates 178 BBBC048 cells and 81 BioVL-QR queries. The three BBBC048 text conditions use the same recognition settings throughout. Main Table~1 reports inference input. Figure~4 of the main paper also accounts for skill construction. Section~\ref{sec:textcvg} examines what happens when a guide accompanies CVG pages.
\par\bigskip

\noindent\begin{minipage}{\linewidth}
  \centering
  \includegraphics[width=\textwidth]{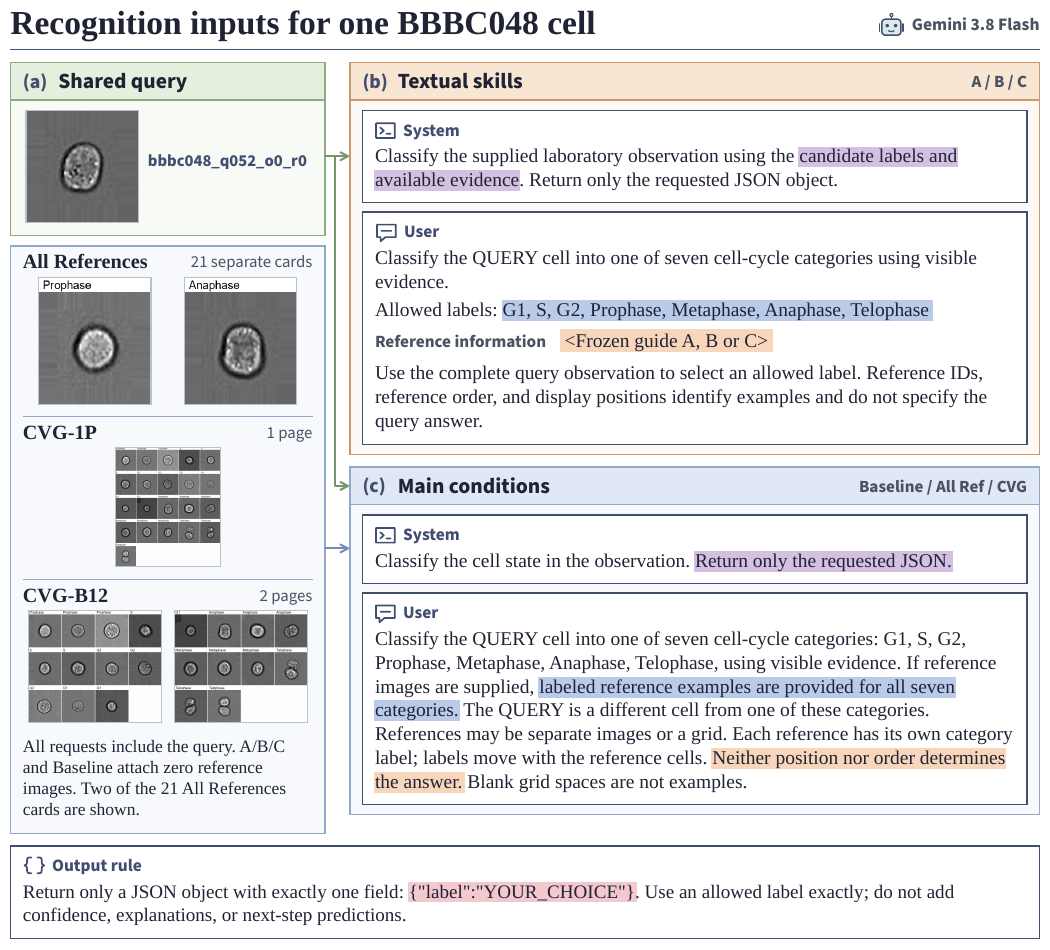}
 \capp{figure}{\textbf{Recognition inputs for a BBBC048 query under different experimental conditions.}
The left panel shows the shared query and three reference presentations: All References (21 separate images), CVG-1P (one page), and CVG-B12 (two pages). Only two individual reference cards are shown for All References.
The upper-right panel illustrates the recognition prompt with a frozen textual guide (A, B, or C) appended to the reference information field.
The lower-right panel shows the prompts for the main conditions (Baseline, All Ref, and CVG), which use the same query and candidate labels without an additional textual guide.
All conditions share the same JSON output rule.}
  \label{fig:appendix_bbbc_recognition}
\end{minipage}\par

\clearpage

\section{Text Guidance and Input-Token Efficiency}

\subsection{Task-specific textual knowledge in CVG}
\label{sec:textcvg}

\par\begingroup\linespread{1.06}\selectfont
\par
The main experiments use CVG with basic task
instructions, including a task description,
candidate labels, and the required response format.
To examine whether task-specific textual knowledge
can further improve CVG, we evaluate GPT-6-Luna
on all 81 BioVL-QR queries and all 178 BBBC048
cells from main Table~2.

\par\medskip
\para{Textual knowledge configuration.}
We use the \emph{Discriminative Text} descriptions
(Condition C in Sec.~\ref{sec:prompts}) as the
task-specific textual component of CVG.
These descriptions summarize class-discriminative
visual cues and potential confusions.
BioVL-QR uses four protocol-specific descriptions,
while BBBC048 uses one class-level description.
All descriptions are constructed solely from the
reference bank, without access to evaluation queries
or answers, and are reused across queries and layouts
within the same task.
This requires neither additional model training
nor complex skill optimization.
For a paired comparison, the prompts differ only
in whether these descriptions are included;
all other inputs and model settings remain fixed.
\par

\par\medskip
\capp{table}{\textbf{GPT-6-Luna with basic task instructions and task-specific textual knowledge in CVG.} Each column block uses the same queries throughout. Correct counts all queries. Acc.\ is percent correct, Input is mean complete-request input tokens, and Time is median successful-request latency in seconds. Bold marks the highest observed accuracy in each block.}\label{tab:gpttextcvg}
\centering\normalsize\setlength{\tabcolsep}{3pt}\renewcommand{\arraystretch}{1.37}
\begin{tabular*}{.96\linewidth}{@{\extracolsep{\fill}}lrrrrrrrr@{}}
\toprule
& \multicolumn{4}{c}{BioVL-QR ($N=81$)} & \multicolumn{4}{c}{BBBC048 ($N=178$)}\\
\cmidrule(lr){2-5}\cmidrule(l){6-9}
Method & Correct & Acc.\ (\%) & Input & Time (s) & Correct & Acc.\ (\%) & Input & Time (s)\\
\midrule
Baseline & 34 & 41.98 & 2,999 & 14.6 & 42 & 23.60 & 230 & 5.8\\
All Ref & 35 & 43.21 & 130,999 & 22.7 & 53 & 29.78 & 1,466 & 9.1\\
\midrule
CVG-1P & 37 & 45.68 & 3,539 & 24.8 & 52 & 29.21 & 864 & 9.1\\
CVG-1P + guide & 48 & 59.26 & 4,270 & 15.3 & 62 & 34.83 & 2,027 & 5.8\\
\midrule
CVG-B12 & 45 & 55.56 & 3,518 & 15.5 & 61 & 34.27 & 1,236 & 4.6\\
CVG-B12 + guide & 50 & \textbf{61.73} & 4,513 & 21.1 & 68 & \textbf{38.20} & 2,603 & 7.4\\
\bottomrule
\end{tabular*}
\par\medskip\raggedright\small
Input covers inference. The one-time construction of
the textual descriptions used 43,748 total tokens for
BioVL-QR and 26,177 for BBBC048.
\par\medskip\normalsize

\par
\par\medskip
\para{Results.}
Under basic instructions, CVG-B12 already
outperforms All Ref on both datasets while using
fewer input tokens.
Adding task-specific textual knowledge further
improves accuracy in all four dataset--layout
comparisons.
On BioVL-QR, CVG-1P and CVG-B12 improve by
13.58 and 6.17 percentage points, respectively;
on BBBC048, the gains are 5.62 and 3.93 points.
CVG-B12 with textual knowledge achieves the
highest accuracy on both datasets, reaching
61.73\% and 38.20\%, respectively.
These improvements come with additional inference
tokens, particularly on BBBC048.

\par\medskip
\para{Practical implications.}
This experiment demonstrates the flexibility of
CVG as a multimodal skill.
It can start with basic task instructions and be
readily enriched with reusable, task-specific
textual knowledge derived from the reference bank.
Combined with compact visual references, this
provides a practical way to build extensible
multimodal skills without complex optimization
or additional model training.
\par

\par\endgroup

\par\medskip\Needspace{6\baselineskip}
\subsection{Accuracy, latency, and token accounting}
\label{sec:costprotocol}

\par
\para{Input-token efficiency.}
Following Sec.~3.4, input-token savings are calculated
relative to All Ref using provider-reported mean input
tokens per query. Input includes task instructions,
query observations, and visual references across all
inference stages, without assuming cache discounts.

\clearpage
\noindent\textbf{Amortized API token accounting.}\enspace\ignorespaces
For Fig.~4, $T_{\rm build}$ includes construction and
validation input/output tokens, while $T_{{\rm infer},i}$
includes all inference-stage tokens for query $i$,
including outputs and reported reasoning tokens counted
once. Repeated predictions are averaged per query.
The amortized total token cost is
\[
\frac{T_{\rm build}}{N}
+\frac{1}{N}\sum_{i=1}^{N}T_{{\rm infer},i}.
\]
MMSkills includes both reference-selection and
recognition calls. Given a labeled reference bank,
CVG constructs its pages locally with zero additional
construction API tokens.
Failed attempts, local rendering costs, and monetary
charges are not included in this token accounting.
Detailed measurements are provided in
Table~\ref{tab:costs}.
\par\medskip
\par

\par\begingroup
\par\noindent\begin{minipage}{\linewidth}
\capp{table}{\textbf{API token accounting for main Fig.~4.}
Build denotes the total one-time skill-construction
tokens. Total is the mean inference input and output
tokens per query, including reported reasoning tokens
counted once. Amort.\ adds Build divided by the number
of distinct evaluation queries $N$.
Values are rounded to the nearest token.
Fig.~4 plots Amort.\ in thousands on a logarithmic
scale.}
\label{tab:costs}

\par\smallskip
\noindent
\begin{minipage}[t]{0.485\linewidth}
\centering
\textbf{Gemini 3.8 Flash}
\par\smallskip
{\small
\renewcommand{\arraystretch}{1.18}
\begin{tabular*}{\linewidth}
{@{\extracolsep{\fill}}lrrr@{}}
\toprule
Method & Build & Total & Amort.\\
\midrule

\multicolumn{4}{@{}l}{\textit{FineBio}, $N=550$}\\
Baseline & 0 & 2,662 & 2,662\\
SkillOpt & 991,693 & 2,554 & 4,357\\
XSkill & 418,888 & 5,843 & 6,605\\
MMSkills & 0 & 11,268 & 11,268\\
All Ref & 0 & 13,318 & 13,318\\
CVG-1P & 0 & 3,867 & 3,867\\
CVG-B12 & 0 & 3,867 & 3,867\\
\midrule

\multicolumn{4}{@{}l}{\textit{BioVL-QR}, $N=81$}\\
Baseline & 0 & 2,609 & 2,609\\
SkillOpt & 924,237 & 4,949 & 16,359\\
XSkill & 788,303 & 4,999 & 14,732\\
MMSkills & 0 & 18,282 & 18,282\\
All Ref & 0 & 15,171 & 15,171\\
CVG-1P & 0 & 5,337 & 5,337\\
CVG-B12 & 0 & 5,916 & 5,916\\
\midrule

\multicolumn{4}{@{}l}{\textit{QPI}, $N=109$}\\
Baseline & 0 & 3,328 & 3,328\\
SkillOpt & 237,483 & 2,005 & 4,184\\
XSkill & 28,504 & 2,946 & 3,208\\
MMSkills & 0 & 7,147 & 7,147\\
All Ref & 0 & 24,152 & 24,152\\
CVG-1P & 0 & 6,409 & 6,409\\
CVG-B12 & 0 & 8,363 & 8,363\\
\midrule

\multicolumn{4}{@{}l}{\textit{BBBC048}, $N=178$}\\
Baseline & 0 & 1,528 & 1,528\\
SkillOpt & 529,475 & 1,528 & 4,503\\
XSkill & 98,157 & 4,869 & 5,421\\
MMSkills & 0 & 9,510 & 9,510\\
All Ref & 0 & 27,094 & 27,094\\
CVG-1P & 0 & 5,653 & 5,653\\
CVG-B12 & 0 & 9,221 & 9,221\\
\bottomrule

\end{tabular*}
}
\end{minipage}
\hfill
\begin{minipage}[t]{0.485\linewidth}
\centering
\textbf{GPT-6-Luna}
\par\smallskip
{\small
\renewcommand{\arraystretch}{1.18}
\begin{tabular*}{\linewidth}
{@{\extracolsep{\fill}}lrrr@{}}
\toprule
Method & Build & Total & Amort.\\
\midrule

\multicolumn{4}{@{}l}{\textit{FineBio}, $N=550$}\\
Baseline & 0 & 3,855 & 3,855\\
SkillOpt & 767,208 & 3,855 & 5,250\\
XSkill & 486,401 & 5,058 & 5,943\\
MMSkills & 0 & 13,593 & 13,593\\
All Ref & 0 & 6,666 & 6,666\\
CVG-1P & 0 & 4,430 & 4,430\\
CVG-B12 & 0 & 4,430 & 4,430\\
\midrule

\multicolumn{4}{@{}l}{\textit{BioVL-QR}, $N=81$}\\
Baseline & 0 & 3,251 & 3,251\\
SkillOpt & 590,290 & 3,290 & 10,577\\
XSkill & 995,975 & 4,375 & 16,671\\
MMSkills & 0 & 12,636 & 12,636\\
All Ref & 0 & 131,181 & 131,181\\
CVG-1P & 0 & 3,724 & 3,724\\
CVG-B12 & 0 & 3,690 & 3,690\\
\midrule

\multicolumn{4}{@{}l}{\textit{QPI}, $N=109$}\\
Baseline & 0 & 1,275 & 1,275\\
SkillOpt & 124,734 & 1,275 & 2,420\\
XSkill & 17,308 & 1,884 & 2,043\\
MMSkills & 0 & 3,048 & 3,048\\
All Ref & 0 & 2,946 & 2,946\\
CVG-1P & 0 & 1,922 & 1,922\\
CVG-B12 & 0 & 2,156 & 2,156\\
\midrule

\multicolumn{4}{@{}l}{\textit{BBBC048}, $N=178$}\\
Baseline & 0 & 422 & 422\\
SkillOpt & 76,227 & 746 & 1,174\\
XSkill & 55,402 & 1,653 & 1,965\\
MMSkills & 0 & 1,716 & 1,716\\
All Ref & 0 & 1,648 & 1,648\\
CVG-1P & 0 & 1,098 & 1,098\\
CVG-B12 & 0 & 1,426 & 1,426\\
\bottomrule

\end{tabular*}
}
\end{minipage}
\end{minipage}\par\smallskip

\par\endgroup

\clearpage
\section{Exploratory Experiments on Visual Reference Use and Model Behavior}\label{sec:explore}
The following probes examine which predictions change when cards move within a page, how matching accuracy varies with target position, and which visual details or relationships models report.

\subsection{Cross-image Evidence Linking with Compact References}
\label{sec:citation_control}

\par\begingroup
\centering

\includegraphics[width=.83\linewidth]
{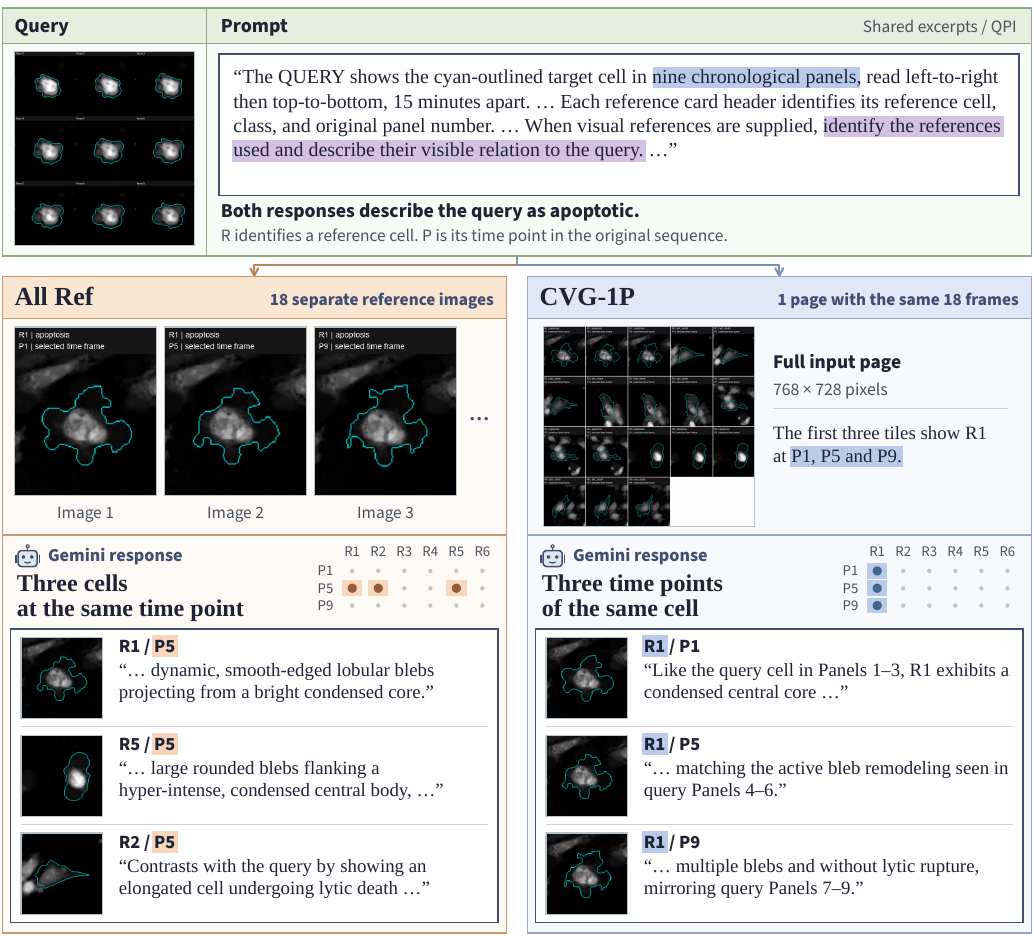}

\capp{figure}{
\textbf{Cross-image comparisons under different
reference presentations.}
For the same QPI query, Gemini cites three reference
images under both All Ref and CVG-1P.
Under All Ref, the cited images represent different
cells at the same time point.
Under CVG-1P, the cited images represent three
time points of the same reference cell, supporting
a temporal comparison with the query.
The right panels show the cited references from
each response.
R denotes a reference cell, and P denotes its
time point. This example is presented as an illustrative case.
}\label{fig:paired_evidence}

\medskip

\par\noindent\begin{minipage}{\linewidth}
\capp{table}{
\textbf{Co-citation of related visual references.}
For each query, we count distinct cited references.
The first two column pairs report the percentage
of responses citing at least two or all three
members of any one group.
The last pair gives the mean number of distinct
images cited.
F denotes separate references, and 1P denotes
a single reference page.
}
\label{tab:citation_control}

\smallskip

{\small
\setlength{\tabcolsep}{3pt}
\begin{tabular*}{.96\linewidth}
{@{\extracolsep{\fill}}llrrrrrrr@{}}

\toprule
&&&
\multicolumn{2}{c}{At least two (\%)}
&\multicolumn{2}{c}{All three (\%)}
&\multicolumn{2}{c}{Mean cited}\\

\cmidrule(lr){4-5}
\cmidrule(lr){6-7}
\cmidrule(l){8-9}

Dataset & Model & Queries
& F & 1P & F & 1P & F & 1P\\
\midrule

QPI & Gemini & 30
& 30.0 & 53.3 & 6.7 & 23.3 & 3.27 & 3.87\\

QPI & GPT-6-Luna & 30
& 56.7 & 66.7 & 23.3 & 36.7 & 2.70 & 2.63\\

BBBC048 & Gemini & 35
& 97.1 & 100.0 & 51.4 & 74.3 & 3.66 & 3.49\\

BBBC048 & GPT-6-Luna & 35
& 57.1 & 82.9 & 14.3 & 37.1 & 1.80 & 2.26\\

\bottomrule
\end{tabular*}
}
\par\medskip
\end{minipage}\par\smallskip

\par\endgroup

\par
\para{Experimental setup.}
 To give each class equal weight, we select 15 queries per QPI class (30 total) from the 109-query cohort after excluding four queries used in an earlier probe. For BBBC048, we select five queries per cell-cycle class (35 total) from the 42-cell diagnostic cohort. Within each class, we favor the least-represented source groups and break ties by a hash of the query ID. We fix these subsets before collecting responses and use the same queries for both models and presentations. We ask Gemini and GPT to identify visible query evidence and cite references that support a similarity or contrast. Each paired prompt provides the same labeled references and relationship metadata; the model chooses what to cite. A QPI group contains three time points of one cell. A BBBC048 group contains three cells with the same class label. Both models use the same single-page mosaics, with $s=768/1292\approx0.594$ for QPI and $s=768/1132\approx0.678$ for BBBC048.

\para{Co-citation of related references.}
As shown in Table~\ref{tab:citation_control},
CVG-1P increases the frequency with which both
models cite multiple related references together
across both datasets.
On QPI, the proportion of responses citing all
three time points increases from 6.7\% to 23.3\%
for Gemini and from 23.3\% to 36.7\% for
GPT-6-Luna.
Similar increases are observed on BBBC048.
Notably, these changes do not always correspond
to an increase in the total number of images cited.

\para{Qualitative example.}
Figure~\ref{fig:paired_evidence} illustrates this behavior on a QPI query.
Under All Ref, Gemini compares different reference
cells at the same time point, whereas under CVG-1P,
it compares multiple time points of the same
reference cell with the query sequence.
Both responses classify the query as apoptotic,
but they organize the supporting visual comparisons
differently.

\para{Summary.}
These observations suggest that compact reference
pages may facilitate the joint consideration and
comparison of related visual examples.
By presenting related images together, CVG can
encourage models to express relationships across
references, beyond treating them as isolated examples.
\par

\subsection{Exploring Alternative Spatial Layouts}\label{sec:matchedcanvas}
We evaluate Gemini 3.8 Flash and GPT-6-Luna on the same 178 BBBC048
cells. Each query uses a single $902\times1019$-pixel page with the
same 21 labeled reference cards in reading order at $s=0.75$.
Figure~\ref{fig:matchedcanvas} shows the three arrangements.

\par\noindent\begin{minipage}{\linewidth}
\centering
\includegraphics[width=.70\linewidth]{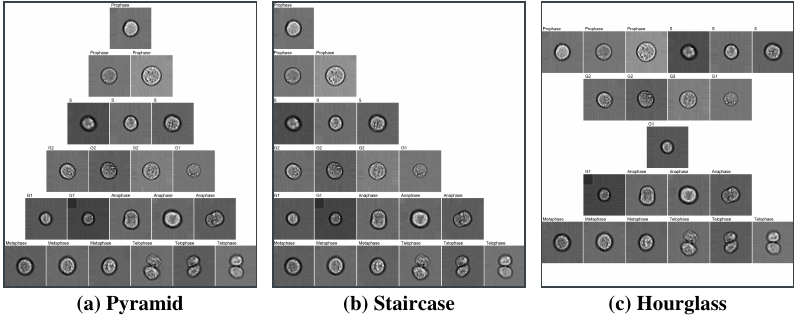}
\capp{figure}{\textbf{Single-page layouts for the same 21 references.}
Each frame outlines one submitted page. The pyramid and staircase have
one to six cards per row, centered and left-aligned, respectively.
The hourglass has 6, 4, 1, 4, and 6 cards in successive rows.}
\label{fig:matchedcanvas}
\end{minipage}\par\medskip

\par\begingroup
\capp{table}{\textbf{Single-page arrangement probe on BBBC048.}
Input and Total are mean tokens per successful request.
Latency is the median across successful requests.}
\label{tab:arrangementprobe}
\centering\tb
\begin{tabular*}{.98\linewidth}{@{\extracolsep{\fill}}llrrrrr@{}}
\toprule
Model & Layout & Correct & Acc. (\%) & Input & Total & Latency (s)\\
\midrule
Gemini 3.8 Flash & Pyramid & 48/178 & 26.97 & 1,979 & 2,190 & 17.17 \\
 & Staircase & 34/178 & 19.10 & 1,282 & 1,304 & 34.54 \\
 & Hourglass & 48/178 & 26.97 & 1,997 & 2,367 & 16.69 \\
\midrule
GPT-6-Luna & Pyramid & 59/178 & 33.15 & 1,342 & 1,552 & 5.16 \\
 & Staircase & 60/178 & 33.71 & 1,344 & 1,566 & 9.48 \\
 & Hourglass & 59/178 & 33.15 & 1,342 & 1,575 & 5.38 \\
\bottomrule
\end{tabular*}\par
\endgroup

\para{Results.}
The effect of spatial arrangement varies across models.
Gemini achieves higher accuracy with the pyramid and
hourglass layouts (26.97\%) than with the staircase
layout (19.10\%).
GPT-6-Luna shows relatively stable accuracy across
the three layouts (33.15\%--33.71\%), with only one
additional correct prediction under the staircase.
These results suggest that spatial arrangement can
affect recognition performance, but no single layout
consistently benefits all models.

\subsection{Fine-grained detail reporting}\label{sec:finedetail}

Given only indexed reference images, the model describes each indicated region independently and marks unclear details as unresolved. We score whether the description explicitly mentions and localizes a target feature withheld from the prompt.
e conduct two complementary probes:
feature localization under different reference
presentations on BBBC048, and local-view comparisons
on FineBio and BioVL-QR.
\par\begingroup
\par\noindent\begin{minipage}{\linewidth}
\centering\includegraphics[width=.86\linewidth]{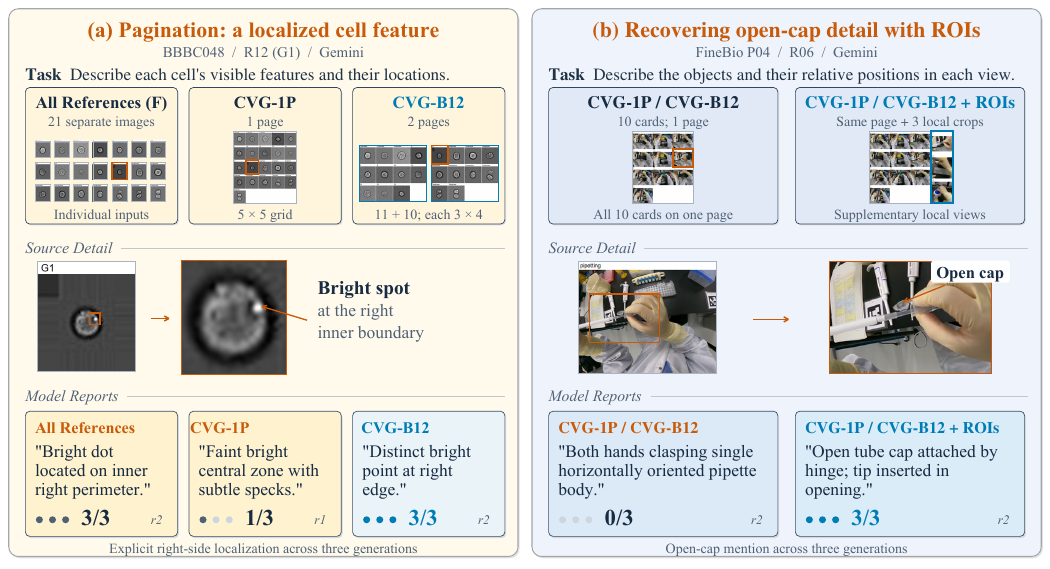}

\capp{figure}{
\textbf{Fine-grained detail reporting under different
reference presentations.}
The left panel traces a localized BBBC048 cell feature
from the source image to Gemini's descriptions under
All Ref, CVG-1P, and CVG-B12.
All Ref thumbnails represent separate image inputs
within one request.
The right panel shows a FineBio probe comparing an
indexed overview alone with the same overview
supplemented by three regions of interest (ROIs).
Fractions count explicit, correctly localized mentions
across three generations; displayed excerpts are
individual examples.
}
\label{fig:detailorig}

\smallskip
\end{minipage}\par\smallskip

\par\noindent\begin{minipage}{\linewidth}
\capp{table}{
\textbf{Target details reported with full images or
local crops.}
Each entry counts explicit, correctly localized mentions across 12 reference cards per dataset, with three generations per card.
The same overview is supplemented with three full images
(Full3) or crops of the same three images (ROI3).
Both conditions use matched canvas dimensions.
}
\label{tab:detailcounts}

\centering\tb
\begin{tabular*}{\linewidth}{@{}l@{\extracolsep{\fill}}rrrr@{}}
\toprule
& \multicolumn{2}{c}{Gemini 3.8 Flash}
& \multicolumn{2}{c}{GPT-6-Luna} \\
\cmidrule(lr){2-3}\cmidrule(l){4-5}
Dataset & Full3 & ROI3 & Full3 & ROI3 \\
\midrule
FineBio & 14/36 & \textbf{24/36} & 14/36 & \textbf{31/36} \\
BioVL-QR & 11/36 & \textbf{28/36} & 21/36 & \textbf{30/36} \\
\bottomrule
\end{tabular*}\par\smallskip
\end{minipage}\par\smallskip

\endgroup

\par
\para{Pagination and layout sensitivity.}
With 21 BBBC048 references, Gemini localizes the
right-side bright spot in 3/3 generations under
All Ref, 1/3 under CVG-1P, and 3/3 under CVG-B12
(Fig.~\ref{fig:detailorig}, left).
This example suggests that pagination can recover
a local feature that is missed under a compact
single-page layout.
However, the effect of reference arrangement is
not uniform across layouts.
In a separate matched-canvas probe, GPT localizes
the R07 feature in 3/3 generations for each
rectangular control, compared with 1/3, 0/3,
and 0/3 for the row-offset, growing-row, and
class-row layouts, respectively. For reference R07 (G2), Gemini explicitly localized the small bright flecks on the right in all three All Ref responses and in none of the three responses under either CVG-1P or CVG-B12.
These results indicate that the accessibility
of local features depends on their presentation,
rather than improving consistently with any
particular arrangement.

\para{Local views.}
We further investigate whether supplementary
local crops can expose details that are difficult
to report from compact overviews.
We extend the open-cap example in Fig.~\ref{fig:detailorig}
(right) to 24 reference cards from eight protocols
across FineBio and BioVL-QR.
For each card, one visible target feature is specified
before inference.
The same indexed overview is supplemented with
either three full reference images (Full3) or crops
from the same three images (ROI3).
We keep canvas dimensions and the number of
additional views fixed, and score explicit feature
mentions with model and condition labels hidden.

As shown in Table~\ref{tab:detailcounts}, ROI3
increases the number of correctly reported details
in all four model--dataset comparisons.

\para{Summary.}
These exploratory results suggest that preserving
all reference examples does not guarantee that
fine-grained visual details remain reliably
accessible to VLMs.
Pagination can recover some local features,
but its effect depends on the reference arrangement
and target feature.
Supplementary ROI views provide a more direct
way to expose local details and improve their
explicit reporting in the tested settings.
Together, these findings motivate future
reference-presentation strategies that combine
compact global overviews with detail-preserving
local views.
\par

\subsection{Controlled dot-pattern matching}\label{sec:dotprobe}

Each scene has 20 labeled dot patterns and one query matching exactly one reference. A pattern consists of a $4\times4$ array of black and gray dots. Four cyclic row shifts of the single $4\times5$ reference page place the target in each row once. Forty scenes yield 160 placements per model, 40 per target row. The four placements within a scene share its visual content. GPT-5.6-Sol and GPT-6-Astra used the same matching prompt and native-resolution PNG inputs, with one $1280\times1152$ reference page or two $1280\times576$ pages. Both used low reasoning effort and a 4,096-token completion limit, with temperature and top-p left unspecified.

\par\begingroup
\begin{center}\begin{minipage}{\linewidth}

\centering\includegraphics[width=0.90\linewidth]{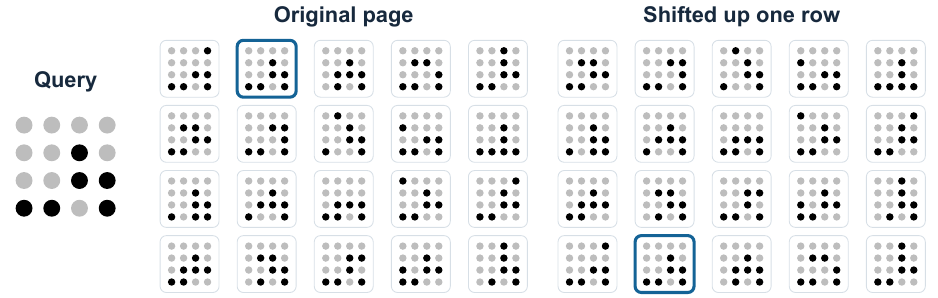}

\capp{figure}{\textbf{One dot-pattern scene.} A cyclic shift up by one row moves the match from row~1 to row~4 in the second column. The blue outlines are for illustration only. Position labels are omitted.}

\end{minipage}\end{center}

Qwen selects a top-row distractor on 33 of 75 valid errors (one further response is invalid); GPT-6-Luna does so on 11 of 27. Under uniform selection among the 19 incorrect candidates, five distractors are in the top row unless the target itself is there, in which case four are. Conditioning on the actual targets of error trials gives excess top-row selection of 18.2 and 14.8 points, respectively. Gemini makes only one error. On the same 160 first presentations, GPT-5.6-Sol and GPT-6-Astra each matched equally many top- and bottom-row targets. Astra's two errors both occurred in the second row.  With two $2\times5$ pages, Sol matched 148/160 and Astra 158/160. Input processing differs across models.

\par\medskip\noindent\begin{minipage}[t]{.54\linewidth}\vspace{0pt}
\centering\includegraphics[width=\linewidth]{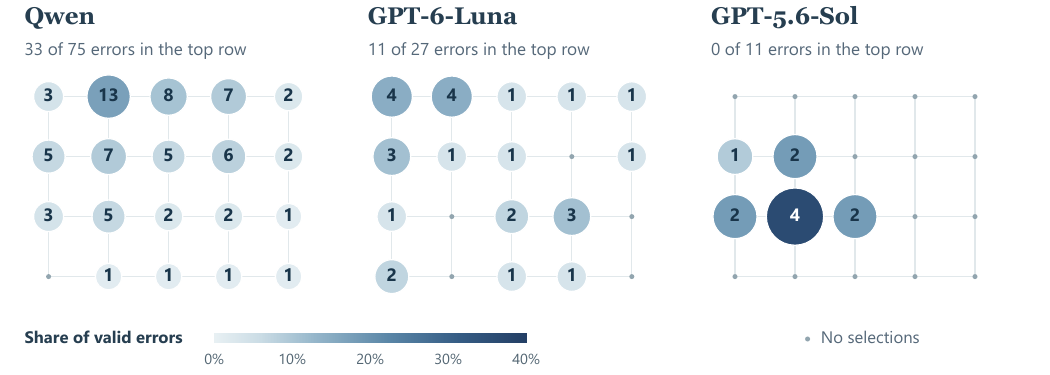}
\capp{figure}{\textbf{Distractor selections by position.} Numbers count incorrect selections at each position on the $4\times5$ reference page. Larger, darker circles indicate a higher share of that model's valid errors.}

\end{minipage}\hfill\begin{minipage}[t]{.43\linewidth}\vspace{0pt}

\capp{table}{\textbf{Single-page matching by target position.} Top and Bottom give correct counts out of 40; Gap is top minus bottom accuracy in percentage points.}\label{tab:dot}

\centering\tb\begin{tabular*}{\linewidth}{@{\extracolsep{\fill}}lrrrr@{}}

\toprule Model & Correct / 160 & Top & Bottom & Gap\\\midrule

Gemini & 159 & 39 & 40 & $-2.5$\\

GPT-6-Luna & 133 & 38 & 31 & $+17.5$\\

GPT-5.6-Sol & 149 & 37 & 37 & $0.0$\\

GPT-6-Astra & 158 & 40 & 40 & $0.0$\\

Qwen & 84 & 32 & 13 & $+47.5$\\\bottomrule

\end{tabular*}\end{minipage}\par\smallskip
\par\endgroup

\twocolumn

\section{Main Experimental Setup and Supporting Results}\label{sec:sdata}

CVG is a reusable multimodal skill for recognizing laboratory observations. For task $q$, the deployed skill pairs task text $T_q$ with visual pages $\mathcal{G}_q$ rendered once from its ordered, labeled examples $\mathcal{R}_q$ (main Eqs.~1, 3--4). Each new observation is submitted with the same text and all pages in one request. CVG-1P and CVG-B12 implement this skill with one page or bounded pages. We evaluate input-token efficiency within each model and report recognition accuracy at the observed input cost.

\subsection{Evaluation cohorts and reference provenance}\label{sec:provenance}
\begin{center}\begin{minipage}{\columnwidth}
\capp{table}{\textbf{Main evaluation cohorts.} $K$ counts labeled reference cards. CVG-1P places all $K$ cards on one page. The last column gives the allocation under CVG-B12. Each row uses one fixed bank.}\label{tab:banks}
\centering\tb
\begin{tabular*}{\linewidth}{@{\extracolsep{\fill}}lrrl@{}}
\toprule Protocol or task & Queries & $K$ & CVG-B12 allocation\\
\midrule
\multicolumn{4}{@{}l}{\emph{FineBio, 550 action clips}}\\
P01 & 63 & 8 & 8\\ P02 & 84 & 8 & 8\\ P03 & 99 & 10 & 10\\
P04 & 123 & 10 & 10\\ P05 & 70 & 10 & 10\\ P06 & 51 & 10 & 10\\ P07 & 60 & 10 & 10\\
\midrule
\multicolumn{4}{@{}l}{\emph{BioVL-QR, 81 protocol-step clips}}\\
Electrophoresis & 14 & 7 & 7\\ ExtractDNA & 10 & 5 & 5\\ Gel & 19 & 7 & 7\\ PurifyDNA & 38 & 16 & 8 + 8\\
\midrule
QPI & 109 & 18 & 9 + 9\\ BBBC048 & 178 & 21 & 11 + 10\\
\bottomrule\end{tabular*}\end{minipage}\end{center}
\para{FineBio~\cite{yagi2025finebio}.} The 66 reference cards come from 19 training videos from 13 participants. The 550 queries come from 35 videos from five other participants in the official test split. 
\para{BioVL-QR~\cite{nishimoto2025biovlqr}.}
Each protocol uses the complete training run with the
upper median annotated duration, breaking ties by run ID.
Electrophoresis~2, ExtractDNA~1, Gel~5 and PurifyDNA~2
supply 35 reference frames.
To expand the evaluation cohort beyond the relatively
small official test split, main Table~2 combines
43 validation and 38 test clips, covering 81 queries
across four protocols.
All reference presentations are evaluated on the same
queries, with each clip weighted equally.
Table~\ref{tab:biovlsplits} reports accuracy on each split using the same predictions.
The construction and selection IDs recorded for
SkillOpt and XSkill do not overlap these 81 queries
(Sec.~\ref{sec:skills}). 
\par\smallskip
\noindent\begin{minipage}{\columnwidth}
\capp{table}{\textbf{BioVL-QR accuracy by official split (\%).} Validation and test contain 43 and 38 clips, respectively. The pooled row combines their predictions over all 81 clips, as in main Table~2.}\label{tab:biovlsplits}
\centering\tb
\begin{tabular*}{\linewidth}{@{\extracolsep{\fill}}lrrrr@{}}
\toprule
Split & No Ref & All Ref & CVG-1P & CVG-B12\\
\midrule
\multicolumn{5}{@{}l}{\emph{Gemini}}\\
Validation & 58.14 & 74.42 & 83.72 & 79.07\\
Test & 52.63 & 63.16 & 76.32 & 73.68\\
Pooled & 55.56 & 69.14 & 80.25 & 76.54\\
\midrule
\multicolumn{5}{@{}l}{\emph{GPT-6-Luna}}\\
Validation & 41.86 & 37.21 & 37.21 & 46.51\\
Test & 42.11 & 50.00 & 55.26 & 65.79\\
Pooled & 41.98 & 43.21 & 45.68 & 55.56\\
\midrule
\multicolumn{5}{@{}l}{\emph{Qwen3.8-Flash}}\\
Validation & 53.49 & 69.77 & 69.77 & 67.44\\
Test & 47.37 & 63.16 & 55.26 & 57.89\\
Pooled & 50.62 & 66.67 & 62.96 & 62.96\\
\bottomrule
\end{tabular*}
\end{minipage}\par\smallskip
\para{BioVL-QR test clips.} On the 38 official test clips, CVG-B12 corrects six All Ref errors for both Gemini and GPT-6-Luna. It loses two previously correct responses for Gemini and none for GPT-6-Luna. For Qwen it gains three and loses five. The test split contains one run per protocol, and PurifyDNA supplies 19 of the 38 clips. 

\para{QPI~\cite{vicar2020qpi}.} Six reference cells each contribute their first, middle and last observations. They come from five treatment-specific fields of view (bp~1 and~3, do~4, st~3 and~4). The 109 query cells come from fields~6 and~7 of the same treatments. References and queries share no field or cell. Each query shows nine observations taken 15 minutes apart.
\para{BBBC048~\cite{bbbc048,eulenberg2017reconstructing,ljosa2012annotated}.} Each of seven classes contributes three references. The 178 queries comprise 30 cells each for G1, S, G2, Prophase and Metaphase, eight for Anaphase and 20 for Telophase. The expanded-bank audit found zero reference/query matches by cell ID, file hash or decoded pixels.

\subsection{Model inputs and CVG page construction}\label{sec:algo}
\paragraph{Page-level scaling.}
The scale $s$ in Sec.~3.2 denotes the resizing factor
applied to a completed reference page.
Its experimental instantiation depends on the rendering
protocol. In the GPT-6-Luna main experiments, we adopt
a common long-edge cap of 768 pixels (L768) across
datasets and layouts.
For a native page of width $W_j$ and height $H_j$,
the page-specific scale is
\[
s_j=\min\left(1,
\frac{768}{\max(W_j,H_j)}\right).
\]
This rule bounds the maximum submitted page dimension
while retaining native resolution for pages whose
long edge does not exceed 768 pixels.
Unlike a common fixed scale, it adapts the resizing
factor to each page's native dimensions.
The resulting effective scales are reported in
Table~\ref{tab:effective_scales}.

\begin{center}
\begin{minipage}{\columnwidth}
\capp{table}{\textbf{Effective page scales under L768 for GPT-6-Luna.}
Each entry gives the linear scale $s_j$ applied to a completed
reference page, rounded to three decimal places.}
\label{tab:effective_scales}
\centering\tb\renewcommand{\arraystretch}{1.38}\smallskip
\begin{tabular*}{\linewidth}{@{\extracolsep{\fill}}lrr@{}}
\toprule
Dataset or protocol & CVG-1P & CVG-B12 \\
\midrule
FineBio P01, P02               & 0.498 & 0.498 \\
FineBio P03--P07               & 0.459 & 0.459 \\
BioVL-QR Electrophoresis, Gel  & 0.555 & 0.555 \\
BioVL-QR ExtractDNA            & 0.740 & 0.740 \\
BioVL-QR PurifyDNA             & 0.369 & 0.555 \\
QPI                            & 0.594 & 0.743 \\
BBBC048                        & 0.678 & 0.959 \\
\bottomrule
\end{tabular*}
\end{minipage}
\end{center}

\begingroup\setlength{\parskip}{4.5pt}
For controlled pagination experiments, we instead
apply a common fixed scale $s_j=s$ to every page,
allowing the relative rendering scale to remain
unchanged as the page count varies.
We use Lanczos resampling and round output
dimensions to the nearest pixel.

For Gemini, we retain native reference pages ($s_j=1$) to preserve
the detail in the rendered cards. In fixed-layout checks on FineBio
and BBBC048, mean input-token counts differed by at most one token
per query across native resolution and the three tested long-edge
caps (1024, 768, and 512 pixels).

\para{Resolution.} A BBBC048 card contains a $66\times66$ cell crop enlarged to $198\times198$ and a 26-pixel label strip. Examples of rendered card dimensions including labels are $512\times416$ on FineBio, $512\times344$ on BioVL-QR, and $256\times304$ on QPI. These dimensions describe the cards used to construct the pages. 

\para{Model settings.}\label{sec:archive} Gemini used temperature 0, low thinking and output limits of 8,192 tokens for skill building and 4,096 for recognition. GPT used low reasoning effort and a 4,096-token limit. FineBio set temperature 0.  Qwen used temperature 0, a 4,096-token limit and thinking disabled.

\subsection{Skill methods in main Fig.~4}
\label{sec:skills}

Main Fig.~4 compares recognition accuracy and API token
usage on the same evaluation queries within each model
and dataset. The compared methods follow their respective
protocols: SkillOpt~\cite{yang2026skillopt} constructs and validates skills
from training trajectories, XSkill~\cite{pmlr-v306-jiang26aq} extracts and merges
trajectory-based guidance, MMSkills~\cite{zhang2026mmskills} selects visual
references for each query before prediction, and CVG
locally constructs fixed visual pages for reuse across
queries.

\par\medskip
\noindent\begin{minipage}{\linewidth}
\centering
\capp{table}{\textbf{Skill construction, validation,
and evaluation samples.}
Build and Val. denote the numbers of distinct examples
used for skill construction and validation, respectively.
Eval. denotes the number of evaluation queries shared
by all methods.}
\label{tab:skill_samples}
\renewcommand{\arraystretch}{1.38}

\smallskip
{\small
\begin{tabular*}{\linewidth}
{@{\extracolsep{\fill}}lrrrr@{}}
\toprule
& \multicolumn{2}{c}{SkillOpt}
& XSkill & All methods\\
\cmidrule(lr){2-3}
Dataset & Build & Val. & Build & Eval.\\
\midrule
FineBio & 66 & 56 & 66 & 550\\
BioVL-QR & 38 & 37 & 124 & 81\\
QPI & 6 & 32 & 6 & 109\\
BBBC048 & 21 & 14 & 21 & 178\\
\bottomrule
\end{tabular*}
}
\end{minipage}
\par\medskip

\para{Reference pools and data splits.}
For FineBio, both SkillOpt and XSkill use the same 66
reference images across seven protocols, with label
headers removed. For QPI, both use six reference cells
with three views per cell; for BBBC048, both use the
same three reference cells per class.
SkillOpt uses separate validation samples: 56 FineBio
clips from different participants, 32 QPI cells from
field~5, and two additional BBBC048 cells per class.
BioVL-QR uses protocol-specific construction and
validation runs. SkillOpt uses runs $(2,1,5,2)$ for
construction and $(3,3,2,3)$ for validation, while
XSkill uses runs 1--4 for Electrophoresis and
ExtractDNA, 1, 2 and 5 for Gel, and 1--3 for PurifyDNA.
These provide 28, 20, 19 and 57 labeled step clips,
respectively. All methods are evaluated on the same
81 BioVL-QR queries.

\para{Scoring protocols.}
On BioVL-QR and BBBC048, XSkill makes three predictions
per query using its frozen skill. Accuracy is calculated
over all $3N$ predictions:
\[
\mathrm{Acc.}
=100\frac{c_1+c_2+c_3}{3N},
\]
where $c_r$ is the number of correct predictions in
repeat $r$. On BioVL-QR, Gemini and GPT-6-Luna obtain
175/243 and 129/243 correct predictions, respectively;
on BBBC048, they obtain 155/534 and 134/534.
FineBio and QPI use one prediction per query.

\para{MMSkills reference pools.}
MMSkills selects references independently for each
evaluation query from the fixed banks in
Table~\ref{tab:banks}. It retains the training-derived
skill text, state descriptions and transition graph,
along with 66 and 35 visual references across protocols
for FineBio and BioVL-QR, respectively.
QPI provides 18 views of six cells, and BBBC048 provides
21 reference images. No additional validation set is
used for MMSkills reference selection.

\par\endgroup
\onecolumn

\subsection{Reference-set size, pagination, and grid geometry}

\subsubsection{Reference-set size and pagination}
\label{sec:banksizes}

\par\begingroup
\centering
\includegraphics[width=.85\linewidth]
{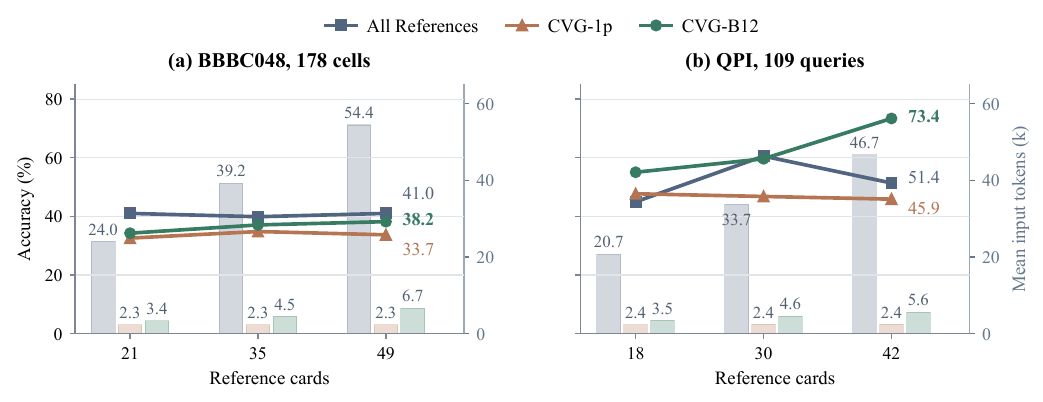}
\capp{figure}{\textbf{Scaling reference banks on fixed Gemini cohorts.}
Lines show recognition accuracy and bars show mean input
tokens per query (thousands) for three nested reference
banks. The query sets remain fixed at 178 BBBC048 cells
and 109 QPI queries. CVG-B12 uses 2/3/5 pages on BBBC048
and 2/3/4 pages on QPI. QPI uses a separate count-neutral growth prompt; consequently, its results at \(K=18\) are not directly comparable with main Table 2.}
\label{fig:bankcurves}
\par\endgroup

\par\begingroup
\capp{table}{\textbf{Pagination strategies on 178 BBBC048 cells.}
Each block uses the same reference bank and query set.
Seq7 places up to seven consecutive cards per $3\times3$
page. Macro is mean class recall. Input and Total are mean
API tokens per query in thousands; Latency is the median
successful-response time in seconds.}
\label{tab:seq}
\centering\tb
\begin{tabular*}{.96\linewidth}
{@{\extracolsep{\fill}}rlrrrrrrr@{}}
\toprule
$K$ & Format & Pages & Correct & Acc. (\%)
& Macro (\%) & Input (k) & Total (k) & Latency (s)\\
\midrule
21 & All Ref & -- & 73 & 41.01 & 46.07 & 24.04 & 27.09 & 15.25\\
   & CVG-1P  & 1  & 58 & 32.58 & 37.62 & 2.34  & 5.65  & 13.99\\
   & CVG-B12 & 2  & 61 & 34.27 & 40.36 & 3.42  & 9.22  & 36.98\\
   & Seq7    & 3  & 59 & 33.15 & 39.40 & 5.07  & 6.59  & 7.95\\
\midrule
35 & All Ref & -- & 71 & 39.89 & 43.81 & 39.23 & 40.63 & 11.51\\
   & CVG-1P  & 1  & 62 & 34.83 & 40.83 & 2.34  & 3.88  & 9.44\\
   & CVG-B12 & 3  & 66 & 37.08 & 42.74 & 4.49  & 5.54  & 7.93\\
   & Seq7    & 5  & 66 & 37.08 & 42.74 & 7.40  & 9.43  & 9.08\\
\midrule
49 & All Ref & -- & 73 & 41.01 & 46.07 & 54.42 & 55.78 & 12.89\\
   & CVG-1P  & 1  & 60 & 33.71 & 39.88 & 2.34  & 3.79  & 10.07\\
   & CVG-B12 & 5  & 68 & 38.20 & 43.69 & 6.66  & 7.93  & 9.42\\
   & Seq7    & 7  & 68 & 38.20 & 43.69 & 9.74  & 12.42 & 11.47\\
\bottomrule
\end{tabular*}
\par\medskip
\par\endgroup

\par

\para{Reference-set scaling.}
We keep the query cohorts fixed while progressively
increasing the number of reference cards (Fig.~S12).
CVG-B12 improves accuracy as the reference set grows
on both datasets.
On BBBC048, accuracy increases from 34.27\% to
38.20\% as the bank grows from 21 to 49 cards,
with input tokens rising from 3.42k to 6.66k.
On QPI, accuracy increases from 55.05\% to 73.39\%
as the bank grows from 18 to 42 cards,
with input rising from 3.47k to 5.64k.
In contrast, All Ref incurs substantially higher
input costs as the reference bank expands.
CVG-1P maintains nearly constant input usage
(2.3k--2.4k tokens) and relatively stable accuracy.
These results show that CVG-B12 can accommodate
larger reference banks with substantially lower
input cost.

\para{Pagination.}
The effect of pagination depends on the model and task,
as shown in Sec.~4.5 and Table~3.
Gemini performs best with two pages on both QPI
and BBBC048, whereas GPT-6-Luna achieves its
highest QPI accuracy with six pages (67.89\%).
On BBBC048, two pages perform best for both models.
We therefore use $B=12$ as a practical shared
configuration rather than a universally optimal
page capacity.

\par\medskip

\subsubsection{Rectangular grid geometry at fixed page assignments}
\label{sec:fixedgrid}

CVG supplies every labeled example in its original
reading order under both CVG-1P and CVG-B12.
The renderer chooses a rectangular grid whose page
aspect ratio is close to one, taking card dimensions,
labels and gutters into account (Sec.~\ref{sec:algo}).
To examine the effect of grid geometry, we compare
alternative row--column configurations while keeping
the reference cards, their order, page assignments,
and rendering scale fixed at $s=0.75$.
Changing the number of rows and columns alters
the resulting page shape.

\par\begingroup
\par\noindent\begin{minipage}{\linewidth}
\noindent\begin{minipage}[c]{.35\linewidth}
\capp{table}{\textbf{Rectangular grid layouts on BBBC048
with GPT-6-Luna.} All layouts use the same 21 references,
split across two pages (11 and 10 cards), and the same
178 queries. All cards are rendered at $s=0.75$.
Grids are specified as rows $\times$ columns.
The diagram shows page~1. Page dimensions are width
$\times$ height. Input and Total are mean tokens per
successful request. Time is median successful-request
latency.}\label{tab:gptfixeds}
\end{minipage}\hfill\begin{minipage}[c]{.62\linewidth}\centering
\includegraphics[width=\linewidth]{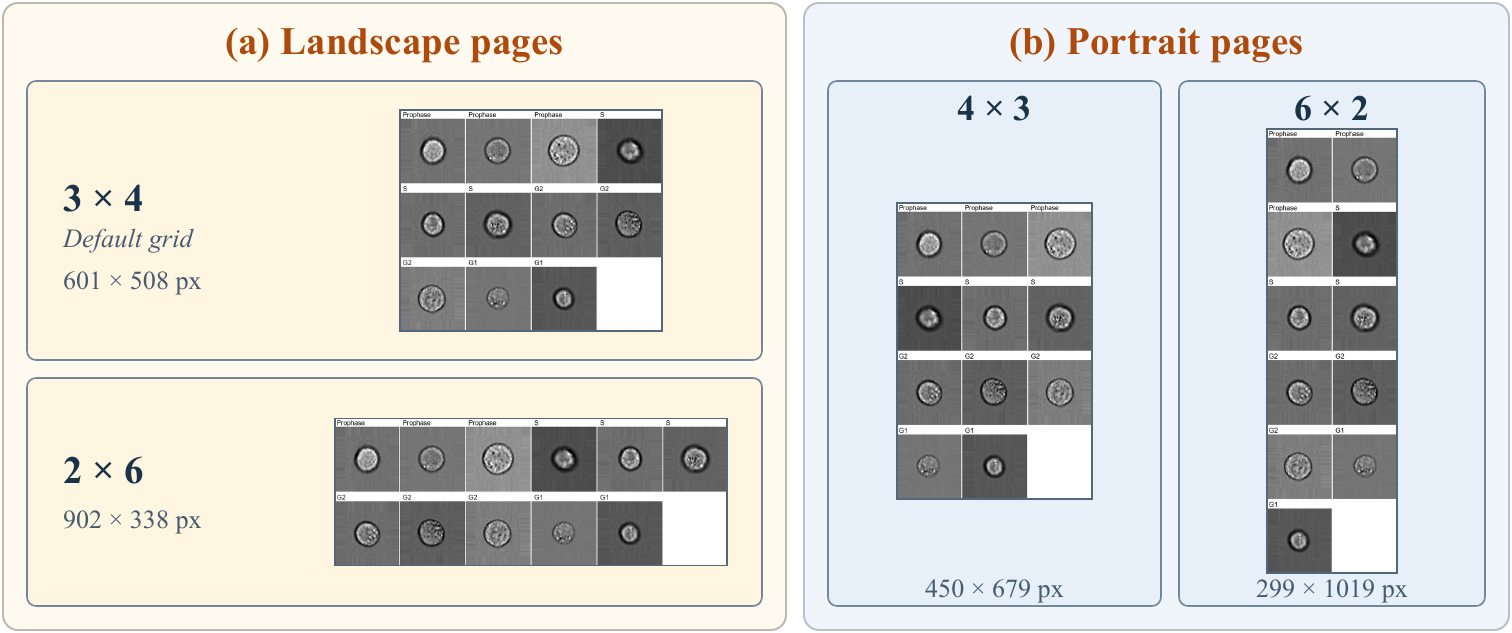}
\end{minipage}\par\medskip\centering
\tb
\begin{tabular*}{.98\linewidth}{@{\extracolsep{\fill}}lcrrrrr@{}}
\toprule
Layout & Page (px) & Correct & Acc. (\%) & Input & Total & Time (s)\\
\midrule
$3\times4$ & $601\times508$ & 60/178 & 33.71 & 833 & 1,022 & 4.93\\[2pt]
$2\times6$ & $902\times338$ & 59/178 & 33.15 & 994 & 1,212 & 7.65\\[2pt]
$4\times3$ & $450\times679$ & 50/178 & 28.09 & 1,022 & 1,197 & 6.97\\[2pt]
$6\times2$ & $299\times1019$ & 59/178 & 33.15 & 998 & 1,189 & 7.78\\[2pt]
\bottomrule
\end{tabular*}\par\medskip
\end{minipage}\par\smallskip

\raggedright\normalsize
Among the tested layouts, the $3\times4$ grid
achieves the highest accuracy (60/178) with the
lowest input usage (833 tokens per query).
The $2\times6$ and $6\times2$ grids both classify
59 cells correctly, while the $4\times3$ grid
classifies 50. These results show that grid geometry
can affect recognition performance and input cost
even at a fixed card scale.
\par\endgroup

\par\begingroup
\par\noindent\begin{minipage}{\linewidth}
\capp{table}{\textbf{Gemini recognition under alternative grids.}
Grids are given as rows $\times$ columns at native page resolution
($s=1$). The default grid follows CVG-1P for one page and CVG-B12
for two pages. Acc.\ is accuracy (\%) and Input is the mean number
of input tokens per request. Both QPI layouts use the same
109 queries and 18 references. In the two-page comparison,
cards 1--9 and 10--18 form the same two groups under both grids.
For BBBC048, parentheses give accuracy after removing Markdown
code fences from otherwise valid JSON responses.}
\label{tab:fixedgrid}
\centering\tb
\begin{tabular*}{.98\linewidth}{@{\extracolsep{\fill}}llrrcrrcrr@{}}
\toprule
&&&&\multicolumn{3}{c}{Default grid (near-square)}
   &\multicolumn{3}{c}{Alternative grid}\\
\cmidrule(lr){5-7}\cmidrule(l){8-10}
Model & Task & $N$ & Pages & Grid & Acc. & Input & Grid & Acc. & Input\\
\midrule
Gemini & FineBio P02 & 21 & 1
  & $3\times3$ & 85.71 & 2,030 & $2\times4$ & 71.43 & 2,012\\
Gemini & FineBio P03 & 19 & 1
  & $4\times3$ & 84.21 & 1,739 & $3\times4$ & 78.95 & 1,743\\
Gemini & FineBio P05 & 9 & 1
  & $4\times3$ & 88.89 & 1,735 & $3\times4$ & 88.89 & 1,739\\
Gemini & FineBio P06 & 15 & 1
  & $4\times3$ & 93.33 & 1,978 & $3\times4$ & 100.00 & 1,982\\
Gemini & QPI & 109 & 1
  & $4\times5$ & 49.54 & 2,394 & $7\times3$ & 46.79 & 2,406\\
Gemini & QPI & 109 & 2
  & $3\times4$ & 57.80 & 3,476 & $3\times3$ & 54.13 & 3,466\\
Gemini & BBBC048 & 178 & 1
  & $5\times5$ & \shortstack[r]{25.28\\(32.58)} & 1,946
  & $7\times3$ & \shortstack[r]{23.03\\(32.58)} & 2,457\\
\bottomrule
\end{tabular*}\par\medskip
\end{minipage}\par\smallskip

\raggedright\normalsize
On FineBio, the default grid yields higher accuracy on P02 and P03,
ties on P05, and gives one fewer correct answer on P06. On the same
109 QPI queries, it gives three more correct answers with one page
and four more with two pages.

For BBBC048, both grids use the same 178 query images and the same
diagnostic prompt, which specifies three references per class.
The default $5\times5$ grid also uses the same native reference page
as CVG-1P in main Table~2, although the main experiment uses
different prompt wording.

Under strict JSON scoring, the $5\times5$ and $7\times3$ grids yield
45/178 (25.28\%) and 41/178 (23.03\%) correct predictions,
respectively. When we strip only Markdown code fences before applying
the same scoring rule, both grids reach 58/178 (32.58\%).
The default grid therefore matches the alternative in accuracy under
this scoring rule while using 511 fewer input tokens per query on
average (1,946 vs.\ 2,457). Together with
Table~\ref{tab:gptfixeds}, this supports a near-square grid as a
practical default in the settings evaluated here.
\par\endgroup

\subsection{Class-level and response-level results}

\subsubsection{BBBC048 recognition across cell-cycle classes}\label{sec:bbbcclasses}

\par\begingroup
We evaluate all four reference presentations on the same
178 cells as in main Table~2. Because the seven cell-cycle
classes have unequal support, we report both all-cell
accuracy and macro recall (balanced accuracy), which
assigns equal weight to each class. Table~\ref{tab:bbbcclassscores}
summarizes the results.

\par\medskip\noindent\begin{minipage}{\linewidth}
\centering
\capp{table}{\textbf{BBBC048 recognition with cell and class
weighting.} Each entry gives all-cell accuracy / macro
recall (\%). Bold marks the highest value for each metric
within a model.}
\label{tab:bbbcclassscores}

\smallskip{\tb\begin{tabular*}{.94\linewidth}
{@{\extracolsep{\fill}}lrrrr@{}}
\toprule
Model & Baseline & All Ref & CVG-1P & CVG-B12\\
\midrule
Gemini
& 28.65 / 29.05
& \textbf{41.01 / 46.07}
& 32.58 / 37.62
& 34.27 / 40.36\\

GPT-6-Luna
& 23.60 / 24.76
& 29.78 / 31.31
& 29.21 / 32.14
& \textbf{34.27 / 36.43}\\

Qwen3.8-Flash
& 28.09 / 28.57
& 32.58 / 32.38
& \textbf{33.71 / 38.33}
& 29.78 / 33.93\\
\bottomrule
\end{tabular*}}\par\medskip\raggedright
\end{minipage}\par\smallskip

\para{Qwen's class-level performance.}
Although CVG-B12 reduces Qwen's overall accuracy
from 32.58\% to 29.78\%, macro recall increases
from 32.38\% to 33.93\%.
CVG-1P improves both metrics, reaching 33.71\%
accuracy and 38.33\% macro recall.
These results indicate that changes in overall
accuracy do not uniformly reflect class-level
recognition performance.
In particular, CVG-B12 correctly identifies
3 of 8 Anaphase cells compared with none under
All Ref.

\par\endgroup

\Needspace{.52\textheight}
\subsubsection{QPI accuracy conditional on a class response}
\label{sec:qpianswers}

\par\begingroup
On each of the same 109 queries, a model can return
a death class, explicitly respond \emph{uncertain},
or produce an invalid output.
Coverage is the proportion returning either death class.
Answered accuracy is the fraction correct among those
class responses.
Overall accuracy equals coverage multiplied by
answered accuracy when all three are expressed
as proportions.

\par\medskip\noindent\begin{minipage}{\linewidth}
\centering
\capp{table}{\textbf{QPI response coverage and recognition
accuracy.} Each presentation is evaluated on the same
109 queries. Uncertain and invalid outputs count as
incorrect in all-query accuracy.}
\label{tab:qpianswers}

\smallskip{\tb\begin{tabular*}{\linewidth}
{@{\extracolsep{\fill}}llrrrrrrr@{}}
\toprule
&&\multicolumn{2}{c}{All queries}
&\multicolumn{3}{c}{Class responses}
&\multicolumn{2}{c}{Other outputs}\\
\cmidrule(lr){3-4}
\cmidrule(lr){5-7}
\cmidrule(l){8-9}
Model & Presentation
& Correct & Acc. (\%)
& Answered & Coverage (\%)
& Ans. acc. (\%)
& Uncertain & Invalid\\
\midrule

Gemini & All Ref
& 52 & 47.71 & 76 & 69.72 & 68.42 & 33 & 0\\
& CVG-1P
& 54 & 49.54 & 78 & 71.56 & 69.23 & 31 & 0\\
& CVG-B12
& 63 & 57.80 & 88 & 80.73 & 71.59 & 21 & 0\\

\midrule

GPT-6-Luna & All Ref
& 64 & 58.72 & 103 & 94.50 & 62.14 & 6 & 0\\
& CVG-1P
& 62 & 56.88 & 104 & 95.41 & 59.62 & 5 & 0\\
& CVG-B12
& 71 & 65.14 & 105 & 96.33 & 67.62 & 4 & 0\\

\midrule

Qwen3.8-Flash & All Ref
& 57 & 52.29 & 85 & 77.98 & 67.06 & 24 & 0\\
& CVG-1P
& 54 & 49.54 & 78 & 71.56 & 69.23 & 30 & 1\\
& CVG-B12
& 37 & 33.94 & 55 & 50.46 & 67.27 & 54 & 0\\

\bottomrule
\end{tabular*}}\par\medskip\raggedright
\end{minipage}\par\smallskip

\para{Qwen's response coverage on QPI.}
CVG-B12 reduces Qwen's all-query accuracy
from 52.29\% to 33.94\%, while answered accuracy
remains nearly unchanged (67.06\% vs.\ 67.27\%).
Instead, response coverage decreases substantially,
from~77.98\%~to~50.46\%.

Among the 53 queries receiving a class response
under both presentations, All Ref and CVG-B12
correctly classify 36 and 35 queries, respectively.

Thus, the observed accuracy degradation is primarily
associated with reduced class-response coverage,
rather than a large difference in recognition accuracy
on jointly answered queries.
\par\endgroup

\end{document}